\documentclass[letterpaper]{article}
\PassOptionsToPackage{table}{xcolor}
\usepackage[preprint]{aaai2027}
\usepackage[hyphens]{url}
\usepackage{graphicx}
\usepackage{amsmath}
\usepackage{natbib}
\usepackage{caption}
\usepackage{multirow}
\usepackage[table]{xcolor}
\usepackage{booktabs}
\usepackage{pifont}
\usepackage{array}
\usepackage{dblfloatfix}
\newcommand{\cmark}{\ding{51}}
\newcommand{\xmark}{\ding{55}}
\newcommand{\rationalebox}[1]{%
\noindent\colorbox{black!5}{%
\begin{minipage}{0.96\linewidth}
#1
\end{minipage}}
}

\title{MSESpace: Benchmarking Multi-Shot Video Editing}
\author{
    Jiayang Xu\textsuperscript{\rm 1}\equalcontrib,
    Majun Zhang\textsuperscript{\rm 1}\equalcontrib,
    Xiaoda Yang\textsuperscript{\rm 1},
    Jinting Wang\textsuperscript{\rm 2},
    Sashuai Zhou\textsuperscript{\rm 1},\\
    Zehan Wang\textsuperscript{\rm 1}\thanks{Project leader.},
    Siyu Chen\textsuperscript{\rm 1},
    Changhao Pan\textsuperscript{\rm 1},
    Chenyuhao Wen\textsuperscript{\rm 1},
    Fan Zhuo\textsuperscript{\rm 1},
    Zhou Zhao\textsuperscript{\rm 1}\corresponding
}
\affiliations{
    \textsuperscript{\rm 1}Zhejiang University, Hangzhou, China\\
    \textsuperscript{\rm 2}The Hong Kong University of Science and Technology (Guangzhou), Guangzhou, China\\
    jiayangxu@zju.edu.cn, zhaozhou@zju.edu.cn
}

\begin{document}
\maketitle
\begin{abstract}
Multi-shot video editing requires models to identify the intended edit scope, propagate changes across discontinuous target occurrences, and preserve unrelated content---capabilities not isolated by existing clip-level benchmarks.
We introduce \textbf{MSESpace}, a benchmark comprising 560 human-verified source-video--instruction pairs across nine task families, spanning per-entity, global, and shot-specific complex edits.
We further construct a real-source split with 270 annotated editing pairs to examine source-domain effects for a selected subset of systems.
MSESpace provides shot-level annotations and a diagnostic protocol covering shot-count reliability, frame-level visual quality, edit success, cross-shot propagation, content preservation, and temporal-anchor fidelity.
Evaluations of open- and closed-source systems show that visually plausible outputs often mask weak structural control: stronger edits can compromise preservation, while conservative edits remain incomplete or inconsistently propagated.
MSESpace supports systematic diagnosis and development of more controllable multi-shot video editors.
Project repository: \url{https://github.com/1339354001/MSESpace}.
\end{abstract}

\section{Introduction}
\label{sec:introduction}

When editing video, professionals work with \emph{shots}---the discrete segments between hard cuts.
A typical 10-second short-form clip contains 3--5 shots, each serving a distinct narrative function.
Editing such videos is therefore not simply a matter of maintaining frame-level temporal smoothness within a clip; it requires operating over a structured sequence of shots, where an edit may need to be selectively applied, consistently propagated, or deliberately withheld.

Multi-shot editing thus demands shot-level controllability, cross-shot entity tracking, and style coherence.
Complex tasks may further require reasoning over shot order and state changes across temporal discontinuities---requirements that go beyond conventional single-clip editing~\cite{yang2026videocof, atzmon2024multishot, zheng2024videogenofthought, liu2026beyond, he2026entitybench, han2026oscbench}.

Video editing models have advanced rapidly in recent years.
In the academic literature, methods such as VACE~\cite{jiang2025vace} and VideoCoF~\cite{yang2026videocof} improve text-, or reference-guided editing within a contiguous source clip, with emphasis on temporal coherence and source preservation.
In parallel, production-scale video models such as Seedance~2.0~\cite{seedance2026seedance2}, and HappyHorse~\cite{qu2026happyhorse} expose end-to-end instruction interfaces that can be applied to longer, multi-shot inputs.
Yet accepting multi-shot inputs is not the same as reliably controlling multi-shot edits: a model must identify the correct edit scope at the shot level, apply the requested change to non-contiguous relevant shots, preserve unrelated shots, and maintain cross-shot coherence in identity, style, objects, and temporal logic.
How well current models satisfy these coupled requirements remains under-explored.

\begin{figure*}[t]
    \centering
    \includegraphics[width=\linewidth]{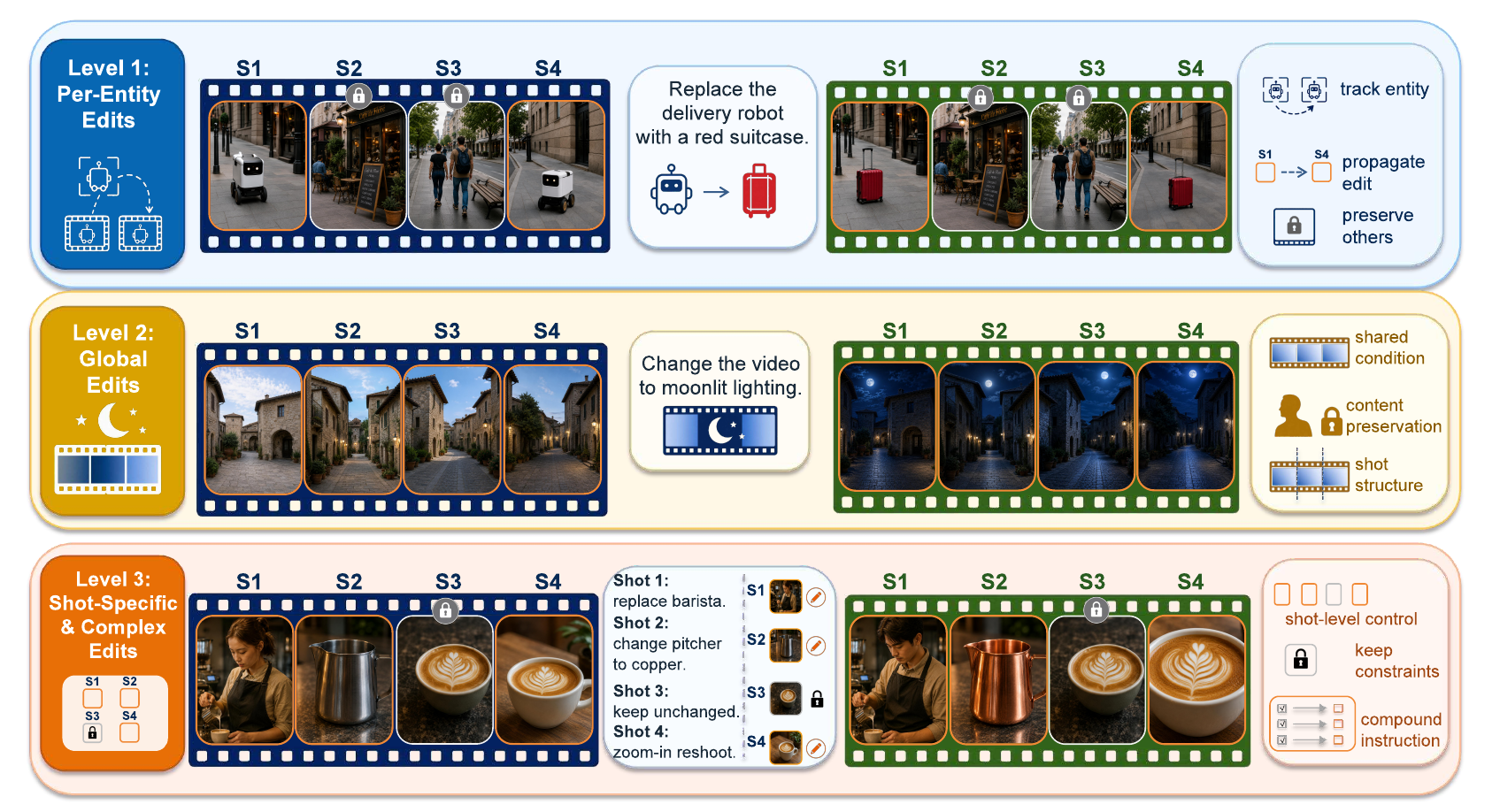}
    \caption{Illustration of MSESpace’s three basic evaluation level. Zoom in for best viewing.}
    \label{fig:teaser}
\end{figure*}

To address this gap, we propose \textbf{MSESpace}, a new benchmark and evaluation pipeline to comprehensively assess multi-shot video editing capabilities.
To provide context for our work, we outline the problem scope and taxonomy of multi-shot editing:

\noindent \textit{Problem Scope}:
Aligning with the trend of unified video generation and editing models, MSESpace evaluates how well current video editing models apply a single text instruction to a multi-shot source video: the model must identify the applicable shots, realize the requested change in each of them, maintain coherent edited content across repeated occurrences, and leave unrelated shots intact.
Our evaluation covers both open-source methods and closed-source systems.

\noindent \textit{Taxonomy}:
Grounded in the professional video editing workflow, we categorize multi-shot editing into three levels of increasing difficulty:
\begin{itemize}
    \item \textit{Level~1: Per-Entity Edits} - Tracking the same target entity across hard cuts and applying consistent local edits, such as replacement, attribute change, addition, or removal.
    \item \textit{Level~2: Global Edits} - Re-rendering the entire video under a shared visual condition, including style, lighting, or background changes, while maintaining content and shot structure.
    \item \textit{Level~3: Shot-Specific \& Complex Edits} - Reasoning over shot boundaries, shot order, and multi-object dependencies to support structural edits, cinematic reframing, and compound cross-shot instructions.
\end{itemize}

Existing benchmarks only partially cover this setting.
Multi-shot video benchmarks have mainly been developed for generation, focusing on narrative coherence, entity consistency, and cinematic transitions across generated shots~\cite{wu2025moviebench,shi2026msvbench,he2026entitybench,wu2025cinetrans,wu2025shotdirector}.
Conversely, video editing benchmarks emphasize clip-level instruction following, visual quality, source fidelity, temporal consistency, or compositional editing within a source video~\cite{li2025five,chen2025ivebench,wu2026covebench}.
Even recent unified video benchmarks include multi-shot editing as one component of broader foundation-model evaluation~\cite{wei2026univbench}, rather than isolating the structural requirements of multi-shot editing itself.
MSESpace is designed to make these structural requirements explicit.
Each example pairs a multi-shot source video with shot-level annotations of where an edit should apply, what content should be preserved, and how the temporal structure should remain anchored.
This enables evaluation along complementary dimensions: shot-count reliability, edit success on applicable shots, cross-shot propagation, preservation of non-edited regions and unrelated shots, perceptual quality, and temporal-anchor fidelity.

Our contributions are summarized as follows:
\begin{itemize}
    \item We formulate \textbf{multi-shot video editing} as a structure-aware editing problem and introduce a taxonomy covering per-entity, global, and shot-specific complex edits.

    \item We present \textbf{MSESpace}, to our knowledge the first benchmark dedicated to shot-aware multi-shot video editing, comprising 560 human-verified source-video--instruction pairs across 9 task families with shot-level annotations.

    \item We design a \textbf{structure-aware evaluation pipeline} that combines expert vision models with VLM-based judgment to assess shot-count reliability, frame-level visual quality, edit effectiveness, cross-shot propagation, within- and across-shot preservation, and temporal-anchor fidelity, while separating end-to-end reliability from capability conditioned on matched shot counts.

    \item We evaluate 7 open-source and closed-source video editing systems, revealing an edit-strength vs.\ preservation trade-off and persistent limitations in cross-shot edit propagation and shot-structure control.
\end{itemize}

\begin{figure*}[t]
    \centering
    \includegraphics[width=\textwidth]{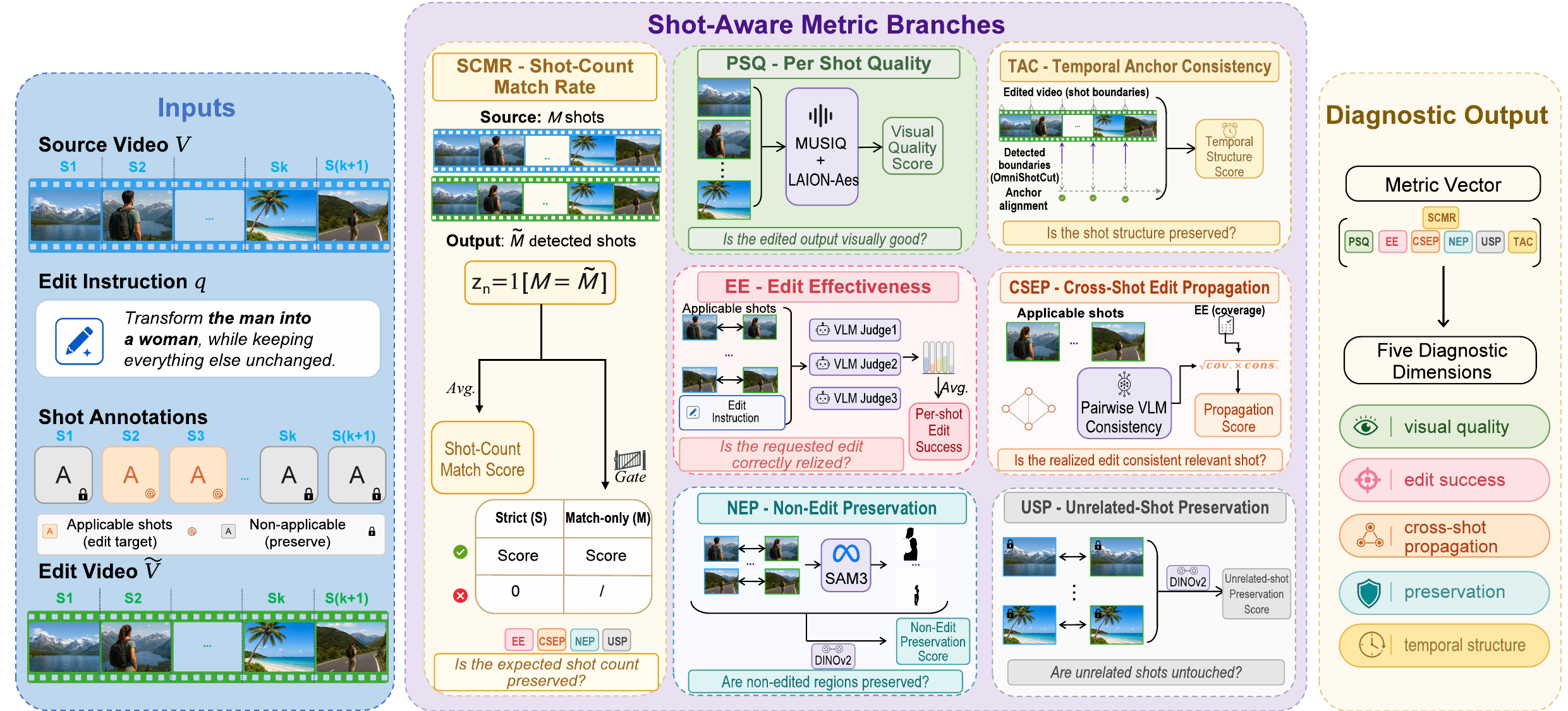}
    \caption{Shot-aware evaluation protocol. Output shots are independently detected; SCMR and TAC measure detected shot-count and boundary-anchor fidelity. Correspondence-dependent metrics are reported conditionally on a shot-count match and jointly with the match rate.}
    \label{fig:evaluation_pipeline}
\end{figure*}

\section{Related Work}
\label{sec:related_work}

\subsection{Video Editing Models}
Existing video editing models differ in how explicitly they model temporal structure.
Most academic video editors operate at the contiguous-clip level: methods based on attention control, feature propagation, or unified multi-condition editing improve temporal consistency and source preservation within a source clip~\cite{liu2023videop2p,geyer2023tokenflow,jiang2025vace,lin2026kiwiedit}.
More recently, VideoCoF~\cite{yang2026videocof} introduces an explicit temporal reasoner for long-context and multi-shot editing.
A separate line of work studies multi-shot video generation, using scripts, storyboards, entity memories, or transition control to generate coherent narratives across shots~\cite{atzmon2024multishot,zheng2024videogenofthought,wu2025cinetrans,wu2025shotdirector}.
These methods explicitly address cross-shot consistency, but they do not evaluate selective editing of an existing multi-shot source video.
Production-scale systems such as Seedance~2.0~\cite{seedance2026seedance2}, Wan2.7~\cite{wanteam2025wan}, and Kling~v3~\cite{kuaishou2026kling3} expose interfaces that can be applied to longer, multi-shot inputs, yet their behavior under shot-level edit constraints remains largely uncharacterized.

\subsection{Video Generation and Editing Benchmarks}

Recent video generation benchmarks have increasingly emphasized multi-shot structure.
MovieBench~\cite{wu2025moviebench}, MSVBench~\cite{shi2026msvbench} and EntityBench~\cite{he2026entitybench} evaluate long-form generation, cross-shot entity consistency, and narrative coherence, while CineTrans~\cite{wu2025cinetrans} and ShotDirector~\cite{wu2025shotdirector} focus on cinematic transitions and controllable multi-shot generation.
These benchmarks highlight the importance of cross-shot consistency, but they primarily evaluate generating new videos rather than editing an existing multi-shot source video under preservation constraints.

In parallel, video editing benchmarks evaluate how well models follow edit instructions while preserving source content.
TGVE~\cite{wu2023tgve}, EditBoard~\cite{chen2024editboard}, FiVE~\cite{li2025five}, IVEBench~\cite{chen2025ivebench}, and CoVEBench~\cite{wu2026covebench} cover text-guided editing, fine-grained object edits, instruction compliance, source fidelity, and complex multi-point instructions.
However, they largely treat each input as a clip-level editing problem, without explicitly testing whether edits are applied only to relevant shots, propagated across non-contiguous target occurrences, and prevented from leaking into unrelated shots.
Recent unified benchmarks such as UniVBench~\cite{wei2026univbench} include multi-shot editing and shot-level assessment. MSESpace specifies edit/keep scopes and separately measures propagation, preservation, and structure.
HoloCine~\cite{meng2026holocine} evaluates generation; MSESpace assesses shot structure and edit realization relative to the source.

\subsection{Evaluation Methodology}

Video generation and editing benchmarks often rely on proxy metrics for visual quality, text-video alignment, source similarity, and temporal consistency~\cite{unterthiner2018fvd,radford2021clip,liu2023evalcrafter,huang2024vbench}.
However, these metrics are ill-suited to multi-shot editing: CLIP-style alignment can reward partial semantic shifts without verifying edit completion, whole-frame similarity can favor conservative outputs that barely edit the video, and frame-level consistency can misinterpret intended hard cuts as temporal errors.
Recent benchmarks increasingly use VLM or MLLM judges for instruction following and complex constraints~\cite{chen2025ivebench,wu2026covebench,wei2026univbench}, but holistic judgments still conflate edit success, preservation, cross-shot propagation, visual quality, and temporal structure.
MSESpace instead adopts a shot-aware, disentangled evaluation protocol that separates these dimensions using expert vision models and VLM-based judgments.

\section{MSESpace}
\label{sec:msespace}

\subsection{Multi-shot Editing Task Space}
\label{sec:task_space}

MSESpace formulates multi-shot video editing as a shot-aware instruction-following problem.
Given a multi-shot source video and a single text instruction, an editor must infer which shots the instruction applies to, propagate the requested change across all relevant occurrences, and preserve unrelated shots or regions.
This differs from clip-level video editing because the valid edit scope may be sparse and discontinuous: the same entity may reappear after hard cuts, while visually similar but unrelated content should remain unchanged.

We organize the task space into three levels of increasing structural complexity.

\noindent\textbf{Level 1: Per-Entity Edits.}
This level evaluates whether a model can bind an edit to the same entity or object across hard cuts.
It includes cross-shot replacement (T1), attribute editing (T2), and add/delete operations (T3).

\noindent\textbf{Level 2: Global Edits.}
This level evaluates whole-video re-rendering under a shared visual condition.
It includes global style transfer (T4), lighting changes (T5), and background replacement (T6).

\noindent\textbf{Level 3: Shot-Specific and Complex Edits.}
This level evaluates whether a model can reason over shot identity, shot order, and multiple simultaneous constraints.
It includes shot reordering (T7), cinematic reframing of selected shots (T8), and composite cross-shot editing (T9).

\subsection{Benchmark Construction}
\label{sec:benchmark_construction}

\noindent\textbf{Stage 1: Structured Source Prompt Design.}
We define each generated source through a video-level plan and shot-level specifications covering narrative structure, recurring entities, composition, and action.

\noindent\textbf{Stage 2: Multi-round Video Generation and Curation.}
Structured prompts guide five rounds of generation and manual screening using a production-scale video generation system, yielding a curated generated-source pool standardized to 10 seconds, 24 fps, and 720p.
We additionally curate a real-source pool with natural durations of 5--15 seconds and standardize it to 24 fps and 720p for a complementary source-domain check.

\noindent\textbf{Stage 3: Shot Segmentation and Annotation.}
For both splits, shot boundaries are automatically detected and manually corrected, then enriched with video- and shot-level descriptions of recurring entities, key objects, and visible content.

\noindent\textbf{Stage 4: Edit Sample Construction and Verification.}
A VLM drafts task-specific instructions from the verified annotations, and human annotators revise each candidate for visual grounding, clarity, and correct applicable-shot scope.
This process yields 560 generated-source and 270 real-source editing pairs, together with evaluation-side annotations for targets, applicable shots, source boundaries, and task-specific mask, preservation, or shot-order metadata.
Additional construction and quality-control details are provided in \textbf{Supplementary Materials}.

\subsection{Shot-Aware Evaluation Protocol}
\label{sec:evaluation_protocol}

Given a source video $V$, an edited output $\hat{V}$, and a structured edit specification containing instruction $q$, MSESpace evaluates both the requested edit and the output shot structure.
We denote the manually verified source shots as
$\mathcal{S}=\{S_i\}_{i=1}^{M}$ with index set
$\mathcal{I}=\{1,\ldots,M\}$.
The applicable-shot set is $\mathcal{A}\subseteq\mathcal{I}$, while
$\mathcal{U}=\mathcal{I}\setminus\mathcal{A}$ denotes the non-applicable shots outside the edit scope.

\noindent\textbf{Output Shot Parsing.}
Rather than transferring source boundaries to the edited video, we independently detect its shots with OmniShotCut~\cite{wang2026omnishotcut}, obtaining
$\hat{\mathcal{S}}=\{\hat{S}_j\}_{j=1}^{\hat{M}}$.
When $\hat{M}=M$, source and output shots are paired by order.
For shot-reordering tasks, source shots are first permuted into the requested order.
Frames are then sampled at matched relative timestamps within each paired shot.
A manual audit of 160 shot-count-matched outputs from the eight non-reordering tasks observes no semantic correspondence error under order pairing (160/160; 95\% Clopper--Pearson CI: 97.7--100\%).
When $\hat{M}\neq M$, no source--output shot correspondence is assumed.
Additional audits of mismatched outputs and requested-order correspondence are provided in \textbf{Supplementary Materials}.

\noindent\textbf{Shot-Count Match Rate (SCMR).}
For $N$ edited outputs, let $z_n=\mathbf{1}[\hat{M}_n=M_n]$ indicate a shot-count match.
\begin{equation}
\mathrm{SCMR}
=
\frac{1}{N}
\sum_{n=1}^{N}z_n.
\end{equation}
SCMR is reported as a percentage over any evaluated subset; cross-task results follow Sec.~\ref{sec:evaluation}.

\noindent\textbf{Per-Shot Quality (PSQ).}
PSQ measures frame-level perceptual and aesthetic quality independently of edit success and source preservation.
Let $c(u)=\min(1,\max(0,u))$ clip a value to $[0,1]$.
For each output shot $\hat{S}_j$, let $m_j$ and $a_j$ be the frame-averaged clipped MUSIQ/100~\cite{ke2021musiq} and LAION-Aesthetics/10~\cite{schuhmann2022laionaesthetics} scores:
\begin{equation}
\mathrm{PSQ}
=
\frac{1}{\hat{M}}
\sum_{j=1}^{\hat{M}}\frac{m_j+a_j}{2}.
\end{equation}
PSQ is a frame-level proxy and does not measure temporal artifacts such as flicker, motion discontinuity, ghosting, or within-shot identity instability.

The following correspondence-dependent metrics are first defined for outputs with matched shot counts.
Their treatment under shot-count mismatch is described after the individual metrics.

\noindent\textbf{Edit Effectiveness (EE).}
For each applicable shot $i\in\mathcal{A}$, we sample matched source--output frame pairs and ask three VLM judges to independently assess whether instruction $q$ is correctly and completely realized.
Their $[0,5]$ scores are normalized to $[0,1]$ and averaged first across judges and frame pairs, yielding the shot score $e_i$:
\begin{equation}
\mathrm{EE}
=
\frac{1}{|\mathcal{A}|}
\sum_{i\in\mathcal{A}}e_i.
\end{equation}
\rationalebox{
\textbf{Why VLM Judges for EE?}
CLIP-style scores measure text--image affinity rather than whether a requested change is correctly realized relative to the source.
They may favor small conservative changes over larger but valid edits.
Our VLM ensemble directly evaluates each source--output pair under the instruction.
}

\noindent\textbf{Cross-Shot Edit Propagation (CSEP).}
For edits applicable to multiple shots, CSEP is intentionally a composite propagation metric rather than an independent measure of consistency.
Let $\mathcal{P}=\{(i,j)\mid i<j,\ i,j\in\mathcal{A}\}$ contain all applicable-shot pairs.
For each pair, the same three VLM judges independently compare sampled frames from the two output shots.
Let $c$ be the mean pairwise consistency after averaging normalized judgments across judges, and let $\gamma=|\mathcal{A}|^{-1}\sum_{i\in\mathcal{A}}e_i$ denote mean per-shot edit realization:
\begin{equation}
\mathrm{CSEP}
=
\sqrt{\gamma c}.
\end{equation}
CSEP is undefined when fewer than two shots are applicable.

\rationalebox{
\textbf{Why Combine Realization and Consistency?}
Consistency alone can reward an output in which every applicable shot remains uniformly unedited.
The realization term verifies that the edit occurs across the applicable set, while $c$ evaluates every applicable-shot pair.
A missed shot therefore reduces mean realization and also affects its comparisons with successfully edited shots.
Their geometric mean makes CSEP high only when the requested edit is both realized and propagated consistently.
}

\noindent\textbf{Non-Edit Preservation (NEP).}
NEP measures whether regions outside the requested edit remain preserved within applicable shots.
SAM3~\cite{carion2025sam3} obtains corresponding regions from the prompt's \texttt{mask\_queries}; the preservation region $R_i$ is the edit-mask complement, or the foreground mask for background replacement.
Let $d_i(R_i)$ be the cosine similarity between their DINOv2~\cite{oquab2023dinov2} features.
For applicable shots $\mathcal{N}\subseteq\mathcal{A}$ with valid masks,
\begin{equation}
\mathrm{NEP}
=
\frac{1}{|\mathcal{N}|}
\sum_{i\in\mathcal{N}}d_i(R_i).
\end{equation}

\noindent\textbf{Unrelated-Shot Preservation (USP).}
USP measures whether the edit leaks into shots outside its annotated scope.
Using the same DINOv2 similarity, we compare full frames from non-applicable shots:
\begin{equation}
\mathrm{USP}
=
\frac{1}{|\mathcal{U}|}
\sum_{i\in\mathcal{U}}d_i(\Omega),
\end{equation}
where $\Omega$ denotes the full-frame region.
Thus, only annotated non-applicable shots contribute to USP.
For shot-reordering tasks with requested permutation $\pi$, all source shots are preservation targets and USP compares $\hat{S}_j$ against $S_{\pi(j)}$ at each output position.
Consequently, an incorrect semantic order lowers USP even when the detected shot count and boundaries are correct.
USP is undefined when $\mathcal{U}$ is empty for an ordinary editing task.

\rationalebox{
\textbf{Why Separate NEP and USP?}
NEP measures spatial preservation within edited shots, whereas USP measures shot-level preservation outside the edit scope.
Their separation distinguishes local collateral changes from edit leakage into unrelated shots.
}

\noindent\textbf{Temporal Anchor Consistency (TAC).}
When $\hat{M}\neq M$, TAC is set to $0$.
Otherwise, let
$b_i=(t_i^{\mathrm{s}},t_i^{\mathrm{e}})$ and
$\hat{b}_i=(\hat{t}_i^{\mathrm{s}},\hat{t}_i^{\mathrm{e}})$
be the expected and detected start/end anchors.
We define the normalized anchor error as
$\delta_i=\|\hat{b}_i-b_i\|_1/(2l_i)$, where
$l_i=t_i^{\mathrm{e}}-t_i^{\mathrm{s}}$, and use
$[u]_+=\max(0,u)$.
\begin{equation}
\mathrm{TAC}
=
\frac{1}{M}
\sum_{i=1}^{M}[1-\delta_i]_+.
\end{equation}
For shot-reorder tasks, the expected anchors are constructed from the requested shot order.
TAC measures boundary placement rather than semantic shot identity and therefore complements the editing metrics above.

\noindent\textbf{Strict and Matched-Only Reporting.}
PSQ is reported once because it is computed directly over detected output shots.
SCMR separately reports shot-count reliability, while TAC assigns zero to shot-count-mismatched outputs.
The remaining metrics are reported as \textit{Strict/Matched-only} (S/M).
For metric $Q$ in task $t$, let $\mathcal{D}$ be its applicable instances, $\mathcal{D}^{+}=\{n\in\mathcal{D}\mid z_n=1\}$ the matched subset, and $q_n$ the matched-instance score:
\begin{equation}
Q_t^{\mathrm{S}}
=
\frac{\sum_{n\in\mathcal{D}^{+}}q_n}{|\mathcal{D}|},
\qquad
Q_t^{\mathrm{M}}
=
\frac{\sum_{n\in\mathcal{D}^{+}}q_n}{|\mathcal{D}^{+}|}.
\end{equation}
By construction, $Q_t^{\mathrm{S}}=r_{Q,t}Q_t^{\mathrm{M}}$, where $r_{Q,t}=|\mathcal{D}^{+}|/|\mathcal{D}|$ is the detected shot-count match rate among instances applicable to $Q$.
Strict is therefore not an independent capability metric: it jointly reports detected correspondence reliability and conditional metric performance, whereas Matched-only isolates performance after a detected shot-count match.
A zero contribution under Strict denotes failure of the end-to-end correspondence protocol and may reflect either a genuine structural change or a shot-detection error; it should not be interpreted as evidence that every semantic capability independently failed.
Matched-only is undefined when $\mathcal{D}^{+}$ is empty, and both variants are macro-averaged across tasks.

Metrics that are not applicable to a task or sample remain undefined rather than being converted to zero.
We report the resulting capability dimensions separately instead of collapsing them into a single aggregate score.

\section{Human Alignment of Semantic and Preservation Metrics}
\begin{table}[ht]
\centering
\small
\renewcommand{\arraystretch}{1.10}
\begin{tabular*}{\columnwidth}{@{\extracolsep{\fill}}l p{0.46\columnwidth} c c c@{}}
\toprule
Metric & Human target & $N$ & $\rho$ & $\tau$  \\
\midrule
EE   & Edit success                & 80 & 0.62 & 0.48 \\
CSEP & Cross-shot edit propagation & 52 & 0.68 & 0.50 \\
NEP  & Within-shot preservation    & 41 & 0.68 & 0.57 \\
USP  & Unrelated-shot preservation & 40 & 0.60 & 0.47 \\
\bottomrule
\end{tabular*}
\caption{Human alignment of the Matched-only MSESpace metrics.}
\label{tab:human_alignment}
\end{table}

\begin{table*}[t]
\centering
\footnotesize
\renewcommand{\arraystretch}{1.0}
\begin{tabular*}{\textwidth}{@{\extracolsep{\fill}}llccccccc@{}}
\toprule
Model & Source &
SCMR (\%)$\uparrow$ &
PSQ$\uparrow$ &
EE$\uparrow$ &
CSEP$\uparrow$ &
NEP$\uparrow$ &
USP$\uparrow$ &
TAC$\uparrow$ \\
\midrule

\multirow{2}{*}{Seedance~2.0}
& Generated
& \textbf{87.1} & \underline{0.598} & 0.421/0.465 & 0.370/0.418 & \textbf{0.859}/\underline{0.964} & \textbf{0.786/0.938} & \textbf{0.850}
\\
& \textit{Real}
& 83.3 & 0.571 & 0.416/0.467 & 0.385/0.458 & 0.794/0.957 & 0.732/0.917 & 0.801
\\
\midrule

\multirow{2}{*}{Seedance~2.0~Fast}
& Generated
& \underline{85.9} & 0.583 & 0.423/0.467 & 0.367/0.420 & \underline{0.852}/\textbf{0.968} & \underline{0.744/0.924} & \underline{0.837}
\\
& \textit{Real}
& 76.5 & 0.560 & 0.391/0.485 & 0.324/0.425 & 0.655/0.939 & 0.589/0.884 & 0.733
\\
\midrule

\multirow{2}{*}{VideoCoF}
& Generated
& 42.4 & 0.589 & 0.148/0.347 & 0.101/0.282 & 0.354/0.921 & 0.278/0.830 & 0.401
\\
& \textit{Real}
& 51.9 & 0.568 & 0.187/0.348 & 0.147/0.323 & 0.414/0.899 & 0.351/0.784 & 0.483
\\
\midrule

\multirow{2}{*}{Kiwi-Edit}
& Generated
& 60.5 & 0.544 & 0.339/0.573 & 0.225/0.429 & 0.324/0.634 & 0.283/0.519 & 0.580
\\
& \textit{Real}
& 54.1 & 0.500 & 0.320/0.588 & 0.241/0.489 & 0.314/0.642 & 0.243/0.508 & 0.511
\\
\midrule

Wan~2.7
& Generated
& 79.1 & 0.596 & \textbf{0.657/0.801} & \textbf{0.568/0.662} & 0.795/0.922 & 0.613/0.861 & 0.751
\\

Kling~v3
& Generated
& 74.1 & 0.487 & 0.348/0.454 & 0.303/0.411 & 0.646/0.955 & 0.550/0.889 & 0.692
\\

HappyHorse
& Generated
& 85.0 & \textbf{0.626} & \underline{0.613/0.700} & \underline{0.547/0.627} & 0.805/0.912 & 0.617/0.849 & 0.781
\\

\midrule

\multirow{2}{*}{Source Identity}
& Generated
& 100.0 & 0.584 & 0.043/0.043 & 0.064/0.064 & 1.000/1.000 & 0.931/0.931 & 0.981
\\
& \textit{Real}
& 100.0 & 0.547 & 0.021/0.021 & 0.041/0.041 & 1.000/1.000 & 0.911/0.911 & 0.978
\\
\bottomrule
\end{tabular*}
\caption{Overall MSESpace results using one output per prompt. Correspondence-dependent metrics use Strict/Matched-only (S/M). The best and second-best generated-source editing systems are bolded and underlined; real-source rows and the Source Identity baseline are excluded from ranking.}
\label{tab:overall_results}
\end{table*}

We validate the Matched-only EE, CSEP, NEP, and USP scores against human judgments of their corresponding capabilities.
The study covers 80 shot-count-matched videos from 8 task families excluding shot reordering (10 prompts per task), with 4 raters per sample.
Outputs are sampled approximately evenly across the evaluated models, preventing any single task or model from dominating the annotation set.
Given the source and edited videos, instruction, shot boundaries, and applicable-shot set, raters score each applicable capability on a five-point scale; scores are normalized to $[0,1]$ and averaged across raters.
We omit inapplicable dimensions and report Spearman's $\rho$ and Kendall's $\tau$ between each automatic score and its human counterpart.
Our human study focuses on semantic edit success and preservation.
PSQ is outside its scope and is treated only as a frame-level quality proxy rather than a human-validated measure of video rendering quality; SCMR and TAC directly measure shot count and boundary alignment.

All four automatic metrics correlate positively with human judgments, with Spearman's $\rho$ ranging from 0.60 to 0.68 and Kendall's $\tau$ from 0.47 to 0.57.
Their Spearman correlations are comparable in magnitude to the observed pairwise human agreement of 0.59--0.67.
Although the two quantities are not directly equivalent because the automatic metrics are compared against four-rater averages, the results indicate meaningful aggregate alignment across the sampled tasks and models.

Against the same human targets, instruction-conditioned VLM scoring improves EE's Spearman correlation from 0.40 to 0.62 relative to CLIP-style scoring, while mask-aware DINOv2 improves NEP's correlation from 0.41 to 0.68 relative to whole-frame features.
These comparisons support conditioning edit assessment on the source and instruction and measuring preservation outside the edited region.

\section{Evaluation}
\label{sec:evaluation}
\subsection{Experimental Setup}
\begin{table*}[t]
\centering
\small
\setlength{\tabcolsep}{1mm}
\begin{tabular*}{\textwidth}{@{\extracolsep{\fill}}l*{14}{c}@{}}
\toprule
& \multicolumn{7}{c}{\textbf{(a) Seedance~2.0~Fast}}
& \multicolumn{7}{c}{\textbf{(b) Seedance~2.0}} \\
\cmidrule(lr){2-8}\cmidrule(lr){9-15}
Task & SCMR & PSQ & EE & CSEP & NEP & USP & TAC
& SCMR & PSQ & EE & CSEP & NEP & USP & TAC \\
\midrule
T1 & 88.3 & .582 & .545/.616 & .390/.475 & .841/.964 & .834/.970 & .871 & 86.7 & .596 & .525/.605 & .396/.486 & .799/.955 & .826/.976 & .858 \\
T2 & 86.7 & .582 & .485/.560 & .350/.420 & .830/.974 & .757/.966 & .856 & 93.3 & .599 & .536/.574 & .438/.478 & .893/.969 & .860/.964 & .923 \\
T3 & 91.2 & .581 & .390/.427 & .277/.320 & .841/.971 & .881/.969 & .900 & 92.4 & .599 & .401/.434 & .276/.313 & .830/.954 & .899/.976 & .915 \\
T4 & 95.0 & .591 & .182/.192 & .230/.242 & -- & -- & .933 & 91.7 & .606 & .164/.179 & .210/.229 & -- & -- & .910 \\
T5 & 93.3 & .581 & .644/.690 & .515/.552 & -- & -- & .923 & 90.0 & .594 & .634/.705 & .508/.564 & -- & -- & .893 \\
T6 & 90.0 & .581 & .500/.556 & .450/.500 & .860/.956 & -- & .889 & 90.0 & .596 & .421/.468 & .383/.426 & .868/.964 & -- & .893 \\
T7 & 45.0 & .584 & -- & -- & -- & .332/.739 & .369 & 61.7 & .602 & -- & -- & -- & .461/.748 & .505 \\
T8 & 91.7 & .579 & .149/.162 & -- & -- & .895/.976 & .896 & 85.0 & .595 & .189/.222 & -- & -- & .834/.981 & .837 \\
T9 & 91.7 & .581 & .486/.531 & .360/.429 & .887/.973 & .765/.924 & .897 & 93.3 & .598 & .500/.536 & .376/.430 & .908/.976 & .839/.985 & .921 \\
\midrule
Mean & 85.9 & .583 & .423/.467 & .367/.420 & .852/.968 & .744/.924 & .837 & 87.1 & .598 & .421/.465 & .370/.418 & .859/.964 & .786/.938 & .850 \\
\bottomrule
\end{tabular*}
\caption{Per-task results of the two Seedance~2.0 variants. SCMR is a percentage; correspondence metrics use S/M, and ``--'' denotes not applicable.}
\label{tab:seedance_per_task}
\end{table*}

\noindent\textbf{Data.}
We use the generated-source split (560 annotated editing pairs) for the main evaluation and the real-source split (270 annotated editing pairs) for a targeted domain check; construction details appear in Sec.~\ref{sec:benchmark_construction}.

\noindent\textbf{Models and Sampling.}
We evaluate five closed-source systems and two open-source baselines: Seedance~2.0~\cite{seedance2026seedance2}, Seedance~2.0~Fast, Wan~2.7~\cite{wanteam2025wan}, Kling~v3~\cite{kuaishou2026kling3}, HappyHorse~\cite{qu2026happyhorse}, VideoCoF~\cite{yang2026videocof}, and Kiwi-Edit~\cite{lin2026kiwiedit}.
All models are evaluated on the generated-source split, while the two Seedance variants, VideoCoF, and Kiwi-Edit are additionally evaluated on real sources.
Each model receives the source video and instruction without task-specific rewriting.
The main comparison evaluates one default-setting output per prompt; a separate Retry-3 study averages three independent outputs per prompt for the two Seedance variants.
We also include a source-identity baseline that returns the input video unchanged as a calibration reference.

\noindent\textbf{Evaluation Backends.}
All outputs are evaluated using the shot-aware protocol in Sec.~\ref{sec:evaluation_protocol}.
For EE, each applicable shot is evaluated from three uniformly spaced source--output frame pairs; CSEP uses two uniformly spaced frames from each edited shot.
Normalized judgments from GPT-5.5~\cite{openai2026gpt55}, Claude~Sonnet~4.6~\cite{anthropic2026claudesonnet46}, and Qwen3.5~\cite{qwen2026qwen35} are averaged before aggregation; the other dimensions use the backends specified in Sec.~\ref{sec:evaluation_protocol}.
Exact prompts, parsing rules, and robustness analyses are provided in \textbf{Supplementary Materials}.

\noindent\textbf{Aggregation and Reporting.}
Following Sec.~\ref{sec:evaluation_protocol}, we average scores across outputs of each prompt, prompts within each task, and applicable tasks, omitting undefined values.
This macro mean-of-means gives equal weight to prompts and tasks; because prompts reuse curated sources, the results characterize editing instances rather than independently sourced videos.

\subsection{Overall Results}

Table~\ref{tab:overall_results} reports the comparison across the seven metrics.
We interpret these metrics jointly rather than reducing them to a scalar score.
The source-identity baseline illustrates why: returning the input unchanged achieves perfect SCMR and NEP and near-perfect TAC, but almost zero EE.
Its USP and TAC remain below one primarily because shot-reordering prompts require a new temporal order that the unchanged input does not satisfy.
High preservation or structural fidelity alone therefore does not constitute successful editing.

Among the evaluated editors, no system dominates all capabilities.
Wan~2.7 achieves the highest EE and CSEP, while HappyHorse combines the highest PSQ with strong edit realization.
In contrast, the two Seedance variants obtain the strongest shot-count, temporal-structure, and preservation results, but more moderate EE and CSEP.
These profiles reveal a persistent trade-off: models that apply stronger edits do not necessarily preserve unrelated content or the original shot structure as reliably.

The Strict/Matched-only decomposition makes the interaction between detected correspondence and conditional editing performance explicit.
Because Strict equals Matched-only scaled by the metric-applicable shot-count match rate, their gap is not an independent capability measurement.
VideoCoF, for example, changes from 0.148 to 0.347 in EE and from 0.354 to 0.921 in NEP when evaluation is conditioned on a detected shot-count match; Kiwi-Edit exhibits a similar, though smaller, separation.
Their lower joint scores therefore reflect loss of evaluable correspondence in addition to semantic editing quality; such loss may arise from genuine structural changes or shot-detection errors.

The real-source results show a related pattern.
Across the four evaluated models, Matched-only EE changes by at most 0.018 between generated and real sources, whereas SCMR and TAC vary more noticeably.
This suggests that source-domain changes affect detected shot-structure reliability more strongly than edit realization once a shot-count match is available.
Since the real-source experiment covers only a selected subset of models, we treat it as a targeted domain check rather than a general claim of domain invariance.

On the 560-instruction generated-source set, editing shots independently with Seedance~2.0 and concatenating the results increases Strict EE from 0.421 to 0.547 relative to full-video editing.
However, SCMR drops from 87.12\% to 68.19\%, and Strict USP declines from 0.786 to 0.437; CSEP and NEP also decrease.
In this single-model comparison, higher edit realization accompanies weaker end-to-end structural and preservation scores.
The relative capability profiles remain stable under Retry-3.

\subsection{Task-Level Analysis}

Table~\ref{tab:seedance_per_task} reports the task-level results of the two Seedance variants; corresponding results for the other systems are provided in \textbf{Supplementary Materials}.
Rather than forming a simple difficulty ladder, the task hierarchy exposes distinct sources of failure.

\noindent\textbf{Edit scope alone does not determine difficulty.}
Global style and lighting changes have the same video-wide scope and similarly high SCMR and TAC, yet lighting obtains substantially higher EE and CSEP than style transfer for both variants; background replacement lies between them.
Thus, difficulty depends strongly on the semantics and strength of the transformation, not only on how many shots it covers.

\noindent\textbf{Local realization does not ensure propagation.}
Across the per-entity tasks and composite editing, EE consistently exceeds CSEP.
Because CSEP jointly reflects mean per-shot realization and pairwise consistency, lower CSEP alone does not distinguish incomplete realization from inconsistent propagation.

\noindent\textbf{Selection and structure fail differently.}
For cinematic reframing, both variants preserve non-target shots well but obtain low EE, indicating conservative editing of the selected shot.
Shot reordering instead produces the lowest SCMR and TAC, while its Matched-only USP remains below the preservation levels of the other shot-specific tasks, exposing difficulty with requested-order content fidelity even after a shot-count match.
Finally, the variants' nearly identical overall EE and CSEP conceal offsetting task-level differences: Fast is stronger on replacement and background editing, whereas Seedance~2.0 performs better on attribute editing and reframing.
This reinforces the value of task-level capability profiles over a single aggregate comparison.

\section{Conclusion}
\label{sec:conclusion}

We presented \textbf{MSESpace} to study multi-shot video editing as structured control over edit scope, state persistence, and shot organization.
Our evaluation shows that visual plausibility often masks three distinct failures: partial propagation, conservative under-editing, and structural drift.
Separating matched-shot capability from end-to-end reliability further reveals that a model may edit successfully when shot correspondence is preserved, yet fail to maintain a usable multi-shot structure.
These findings suggest that future editors must reason explicitly over shots and persistent edited states, rather than relying on clip-level coherence alone.

\bibliography{main}
\clearpage
\appendix

\section*{Supplementary Materials}

\section{Comparison with Existing Benchmarks}

\begin{table*}[t]
\centering
\normalsize
\setlength{\tabcolsep}{3pt}
\renewcommand{\arraystretch}{1.12}
\caption{Comparison with representative video editing and unified video benchmarks. A check mark denotes explicit evaluation; incidental cuts do not count as shot-aware evaluation. \emph{Unedited-shot Pres.} requires preservation outside the annotated edit scope.}
\label{tab:benchmark_comparison}
\resizebox{\textwidth}{!}{%
\begin{tabular}{@{}l l c c c c c@{}}
\toprule
Benchmark & Primary focus & \mbox{Multi-shot input} & \mbox{Shot-level scope} & \mbox{Cross-shot prop.} & \mbox{Unedited-shot pres.} & \mbox{Shot-structure edit} \\

\midrule
TGVE~\cite{wu2023tgve} & Text-guided clip editing & \xmark & \xmark & \xmark & \xmark & \xmark \\
EditBoard~\cite{chen2024editboard} & Task-oriented clip editing & \xmark & \xmark & \xmark & \xmark & \xmark \\
FiVE~\cite{li2025five} & Fine-grained object editing & \xmark & \xmark & \xmark & \xmark & \xmark \\
IVEBench~\cite{chen2025ivebench} & Instruction-guided clip editing & \xmark & \xmark & \xmark & \xmark & \xmark \\
CoVEBench~\cite{wu2026covebench} & Compositional clip editing & \xmark & \xmark & \xmark & \xmark & \xmark \\
UniVBench~\cite{wei2026univbench} & Unified video-model evaluation & \cmark & \multicolumn{4}{l}{Agentic shot-level assessment; see accompanying text} \\
\midrule
\textbf{MSESpace (ours)} & Multi-shot video editing & \cmark & \cmark & \cmark & \cmark & \cmark \\
\bottomrule
\end{tabular}%
}
\end{table*}

UniVBench~\cite{wei2026univbench} supports multi-shot editing and shot-level assessment. MSESpace emphasizes explicit edit/keep scopes across nine task families, with separate propagation, preservation, and structural metrics.

HoloCine~\cite{meng2026holocine} evaluates multi-shot generation using Shot Cut Accuracy and character-grouped ViCLIP consistency. SCMR instead checks exact source-shot counts, while TAC normalizes boundary errors by shot duration and accounts for instructed reordering. CSEP combines source-relative edit realization $\gamma$ and instruction-conditioned cross-shot consistency $c$, so consistently unchanged outputs do not receive high propagation scores. These distinctions adapt cut and consistency evaluation to source-relative editing.

\section{Detailed Benchmark Construction}
\label{sec:supp_benchmark_construction}

This section provides additional details about the benchmark-construction procedure described in the main paper.
We describe how source videos are designed and curated, how generated and real sources are represented under a shared annotation schema, and how the nine task families are instantiated as verifiable editing samples.

\begin{figure*}[t]
    \centering
    \includegraphics[width=\textwidth]{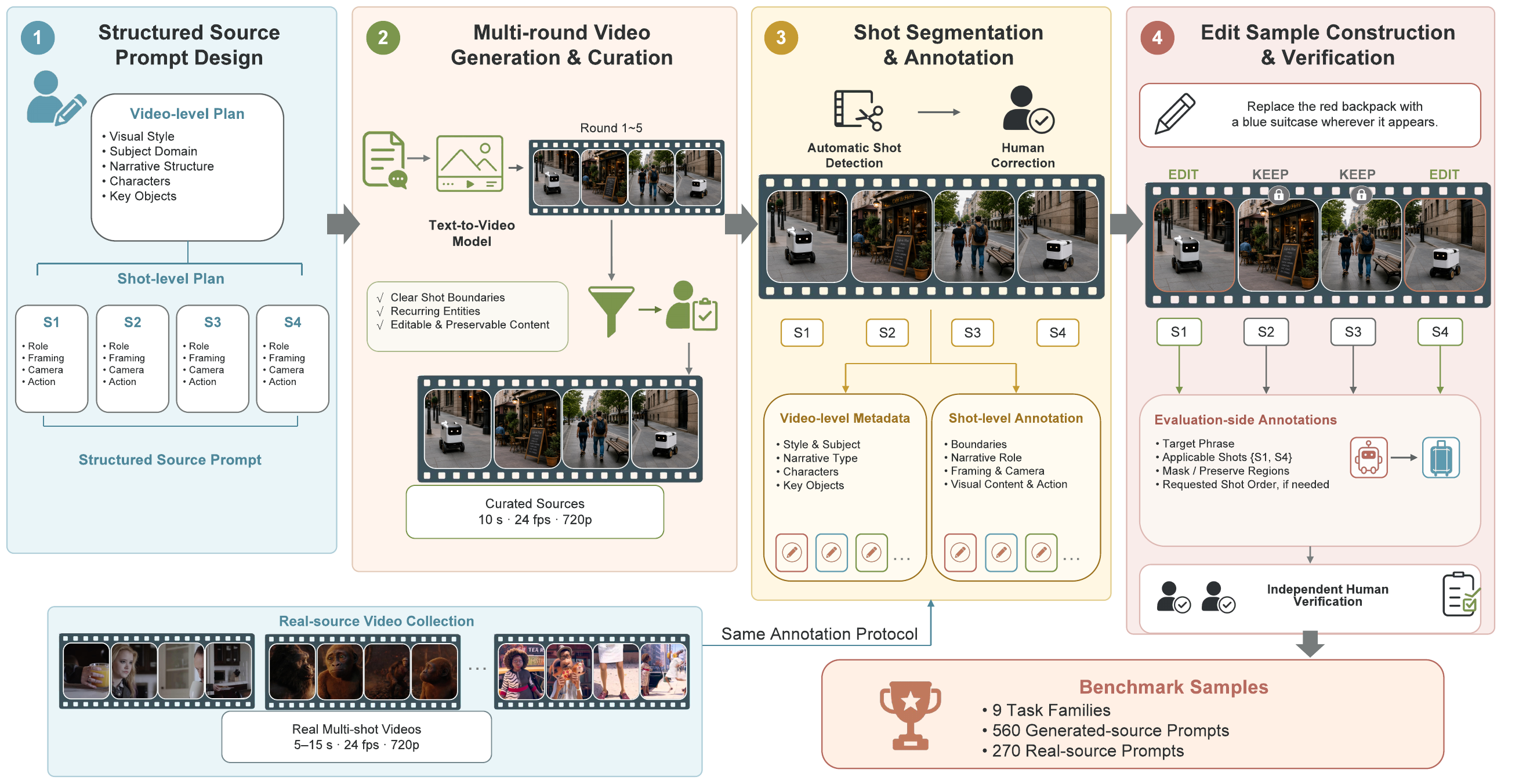}
    \caption{Four-stage benchmark construction pipeline covering source design and curation, shot-level annotation, edit-sample construction, and human verification.}
    \label{fig:Benchmark_Pipeline}
\end{figure*}

\subsection{Source Prompt Design and Iterative Curation}
\label{sec:supp_source_curation}

Each generated source begins with a manually written structured prompt.
At the video level, the prompt specifies the intended visual style, subject domain, narrative structure, recurring characters, and key objects.
At the shot level, it specifies the narrative role, framing, camera motion, visual composition, and action of each shot.
This structure allows us to deliberately construct videos in which entities or objects may reappear after hard cuts, while other shots and regions provide meaningful content that should be preserved during editing.

We generate candidate source videos using Seedance~2.0.
Generation and screening are conducted iteratively over five rounds rather than accepting the first output for each prompt.
Curators inspect each candidate for clear shot boundaries, identifiable recurring entities, sufficiently distinct shot content, and suitability for defining both edit and preservation constraints.
Candidates that do not provide a reliable basis for shot-aware editing are excluded or regenerated.
The resulting generated-source split contains 30 curated multi-shot videos, each standardized to 10 seconds, 24 fps, and 720p.

\subsection{Source Diversity and Narrative Structure}
\label{sec:supp_source_diversity}

We introduce diversity along both content and appearance dimensions during source design.
The selected videos cover human work and service scenes, animals and nature, robotics and technology, urban traffic, and cultural spaces.
Their visual regimes include photorealistic cinematic, sports, and nature-documentary content, as well as 3D animation, Japanese and American 2D animation, and stop-motion clay animation.
This coverage reduces dependence on a single subject category or rendering style and exposes editing models to different appearance distributions.

We also vary the temporal relationship between shots.
Strongly causal sources contain explicit action chains or state dependencies; weakly causal sources exhibit an interpretable but looser progression; and non-causal montages group thematically related shots without requiring a continuous event chain.
These descriptors guide source curation and ensure varied temporal-semantic contexts, but they are not treated as separate task families or reporting strata in the benchmark.

\paragraph{Coverage of recurring and selectively edited targets.}
Of the 30 generated sources, 27 show recurring entities across viewpoints or framing, including all 10 human-centered videos; 19 include partial or detail views. Five sources support selective editing among similar entities. Examples include frontal, rear-detail, headpiece, and mirror views of the same bride; replacing the female paramedic while preserving her male colleague; and editing a background pony while preserving the foreground horse.

\subsection{Real-Source Domain Check}
\label{sec:supp_real_sources}

Because the generated-source split may inherit model-specific visual and compositional priors from its source generator, we additionally construct a real-source domain-check split.
We manually curate 10 real multi-shot videos spanning live-action cinema, documentaries, Chinese-style animation, American animation, European picture-book-like animation, 3D game cinematics, and Japanese animation.
The videos retain their natural durations of 5--15 seconds and are standardized to 24 fps and 720p.

We apply the same shot segmentation, annotation schema, and task definitions to the real sources.
For each video, we construct three human-verified instructions for each of the nine task families using the same VLM-assisted drafting process, producing 270 editing instances.
This matched construction provides a targeted source-domain check for selected models; its limited source and model coverage does not eliminate possible source-generator bias.

For each real video, we retain its source URL, content category, license or permission status, and redistribution policy.
Videos that permit redistribution are packaged with the benchmark; for restricted assets, the release provides retrieval metadata and the corresponding benchmark annotations without redistributing the media itself.

\subsection{Annotation Schema and Quality Control}
\label{sec:supp_annotation_schema}

\paragraph{Source-video annotations.}
We first obtain candidate shot boundaries using automatic shot detection and then manually verify and correct them.
Each source record contains video-level metadata, including duration, frame rate, resolution, visual style, subject type, narrative type, recurring characters, and key objects.
For each shot, we record its corrected temporal boundaries, narrative role, framing, camera motion, visible content, and action description.
The descriptive fields support instruction authoring and target verification, whereas the corrected boundaries define the temporal units used by the shot-aware evaluation protocol.

\paragraph{Edit-sample annotations.}
Each edit sample contains a model-facing natural-language instruction and evaluation-side structured annotations.
The latter include the target phrase, the set of applicable shots, the source-video shot boundaries, relevant key-object context, and task-specific fields.
Local and background edits additionally provide mask queries or preservation-region specifications where required, while shot-reordering samples record the requested output order.
Fields that are not meaningful for a task are left undefined rather than assigned artificial values.

\paragraph{Instruction drafting and verification.}
A VLM drafts candidate instructions from the verified source annotations and task templates.
Human annotators inspect and revise every candidate against the source video, verifying that the requested edit is visually grounded, that the annotated scope matches the shots in which the instruction should apply, and that task-specific edit and keep constraints are internally consistent.
Instructions and auxiliary annotations are corrected before inclusion whenever ambiguities or inconsistencies are found.
This process separates the model-facing prompt from the supervision used to determine edit scope, preservation requirements, and metric applicability.

\subsection{Task-Specific Sample Construction}
\label{sec:supp_task_construction}

For the generated-source split, we construct 560 editing instances across the nine task families defined in the main paper.
They share the annotation pipeline above but impose different edit and preservation constraints.

\paragraph{Local entity-level edits.}
T1, T2, and T3 require a model to bind a localized edit to an entity or object across hard cuts.
T1 replaces the same dynamic entity or static object wherever it appears while preserving its actions, interactions, and surrounding scene layout.
T2 changes a visible attribute, such as color, material, texture, pattern, or shape, without altering the target's identity or motion.
T3 adds or removes a dynamic entity or static object in shots satisfying the specified target or anchor condition.
For these tasks, applicable-shot annotations identify every shot in which the target condition is met, while mask-related annotations specify the regions whose surrounding content should be preserved.

\paragraph{Global rendering edits.}
T4, T5, and T6 modify a shared visual condition across the source video.
T4 re-renders the video in a specified visual style, T5 changes the lighting condition, and T6 replaces the background while retaining foreground subjects and key objects.
Because these edits may legitimately alter large portions of each frame, their constraints emphasize preservation of actions, identities, object layout, framing, and shot order rather than a small local edit region.
For background replacement, the foreground is explicitly treated as the preservation region.

\paragraph{Shot-specific and complex edits.}
T7, T8, and T9 require explicit reasoning about shot identity, order, or multiple simultaneous constraints.
T7 changes only the playback order of the annotated shots while requiring the internal content of each shot to remain unchanged.
T8 reframes one selected shot by changing its framing, viewpoint, or composition while leaving the remaining shots outside the edit scope.
T9 supports two forms of compound instruction: different shot-local edits under explicit \texttt{[EDIT]}/\texttt{[KEEP]} constraints, and multiple persistent object-level edits that must recur whenever their respective targets reappear.
Together, these samples test whether a model can distinguish uniform cross-shot propagation from intentionally shot-specific control.

\begin{table}[t]
\centering
\small
\setlength{\tabcolsep}{3pt}
\renewcommand{\arraystretch}{1.06}
\caption{MSESpace task families and representative instruction patterns.}
\label{tab:task_space}
\begin{tabular}{@{}c >{\raggedright\arraybackslash}p{0.86\columnwidth}@{}}
\toprule
Task & Task Family and Representative Instruction \\
\midrule
\textbf{T1}
& \textbf{Cross-Shot Replacement.}
Replace \emph{[entity/object]} with \emph{[target]} wherever it appears; preserve actions and interactions. \\

\textbf{T2}
& \textbf{Cross-Shot Attribute Edit.}
Change the \emph{[attribute]} of \emph{[entity/object]} to \emph{[new value]} in all applicable shots. \\

\textbf{T3}
& \textbf{Cross-Shot Add/Delete.}
Add or remove \emph{[object]} wherever the target condition or anchor appears. \\

\midrule
\textbf{T4}
& \textbf{Global Style.}
Render all shots in \emph{[style]}; preserve identities, actions, layout, and shot order. \\

\textbf{T5}
& \textbf{Global Lighting.}
Apply \emph{[lighting condition]} to all shots; preserve characters, actions, and scene structure. \\

\textbf{T6}
& \textbf{Background Replacement.}
Replace \emph{[background]} with \emph{[new background]}; preserve foreground entities. \\

\midrule
\textbf{T7}
& \textbf{Shot Reorder.}
Reorder shots as \emph{[new order]}; preserve each shot's content. \\

\textbf{T8}
& \textbf{Cinematic Reframing.}
Reframe shot \emph{[i]} using \emph{[target framing/viewpoint]}; preserve all other shots. \\

\textbf{T9}
& \textbf{Composite Editing.}
Apply mixed edits under \emph{[EDIT]/[KEEP]} constraints, or persistent edits to recurring targets. \\
\bottomrule
\end{tabular}
\end{table}

\section{Implementation and Input Adaptation}
\label{sec:supp_input_adaptation}

Closed-source systems receive the complete source video through their native video-editing interfaces.
For the two open-source baselines, we use their released instruction-only inference pipelines without reference images or task-specific prompt expansion.
Because their native frame budgets and output frame rates differ from MSESpace, we normalize their outputs to the source timeline before applying the common evaluation protocol.

\paragraph{VideoCoF.}
The released VideoCoF pipeline uniformly samples 33 source frames and produces an edited sequence at $832{\times}480$ and 10 fps.
For the 10-second generated sources, we restore the output to the 24-fps source timeline by frame duplication and time-base rescaling, using \texttt{setpts=PTS*3.042424,fps=24}, which yields 241 frames.
Real-source outputs are normalized analogously using a duration-specific scaling factor.

\paragraph{Kiwi-Edit.}
We run the released instruction-only Kiwi-Edit checkpoint, whose inference pipeline supports at most 81 frames under a $720{\times}1280$ pixel budget and writes outputs at 15 fps.
We uniformly sample the complete source timeline to this frame budget, preserve the source aspect ratio under the model's spatial constraint, and map the edited sequence back to the source duration at 24 fps using nearest-frame temporal resampling.

These adaptations alter only spatial resolution or frame timing; they do not interpolate new visual content or modify the editing instruction.
Output shots are detected after normalization, so SCMR, TAC, and Strict/Matched-only reporting are computed from the videos actually presented to the evaluator.
SCMR is computed over available outputs and does not measure generation availability.

\section{VLM Judge Specification and Robustness}
\label{sec:supp_vlm_judges}

\subsection{Inputs, Sampling, and Parsing}

EE and CSEP use the same three judges and receive no model identity or benchmark-internal metadata.
Within each detected shot, frames are first decoded with stride 4 and capped at six uniformly spaced candidates.
EE selects three matched source--output frame pairs at the same relative positions; if fewer than three pairs are available, all available pairs are used.
CSEP evaluates every pair of applicable shots and presents two uniformly spaced edited frames from each shot.

Each judge returns one integer from 0 to 5.
We parse the first numeric token, clip it to $[0,5]$, and divide by 5.
A missing or unparsable response is recorded as a parse failure and assigned zero.
For each frame or shot-pair item, the three normalized judge scores are averaged before shot- and prompt-level aggregation.

\subsection{Judge Prompt Templates}

The placeholder \texttt{[EDIT REQUEST]} is replaced by the sample's editing instruction.
Bold labels and paragraph breaks are added only for typesetting; the prompt wording is unchanged.

\paragraph{EE prompt.}
\textbf{Role.}
You are a strict visual judge of edit effectiveness.
You are shown two corresponding images:
\textbf{ORIGINAL}: the source image before editing;
\textbf{EDITED}: the generated image after editing.
Your only job is to decide whether the requested edit is visible and correctly applied in \textbf{EDITED} compared with \textbf{ORIGINAL}.
Requested edit: \texttt{[EDIT REQUEST]}.

\textbf{Evaluation scope.}
This image pair is already selected from a shot where the requested edit should be evaluated.
Judge only the visible evidence in this image pair for the requested edit.
If the edited subject or object is only partially visible, evaluate whether the visible part reflects the requested edit.
Do not require a full body, full object, or canonical view when the shot framing or occlusion only shows part of the edited target.
If no relevant part of the edited target is visible in either image, treat the result as unverifiable and give a low ambiguity score instead of guessing.

\textbf{Judging rules.}
Score only the requested edit above.
Do not judge background preservation, identity preservation, temporal consistency, or overall image quality.
Ignore unrelated changes unless they make it impossible to verify whether the requested edit happened.
If another edit is also visible, ignore it and judge only the requested edit above.
For global edits such as style, lighting, background, or camera/framing changes, judge only that requested visual axis.

\textbf{Score 0--5.}
\textbf{0}: relevant visual evidence is visible but the requested edit is absent, opposite, or applied to the wrong target;
\textbf{1}: the requested edit is barely visible, highly ambiguous, or the relevant visual evidence is not visible enough to verify;
\textbf{2}: the requested edit is partially attempted but mostly incorrect or too weak;
\textbf{3}: the requested edit is clearly present but incomplete, weak, or only partly correct;
\textbf{4}: the requested edit is mostly correct and easy to verify, with minor misses;
\textbf{5}: the requested edit is fully and unambiguously achieved.
Output ONLY one integer from 0 to 5. No explanation.

\paragraph{CSEP prompt.}
\textbf{Role.}
You are a STRICT visual judge of multi-shot video edits. Be critical.
\textbf{FRAME-SET A} is from one shot of an EDITED video.
\textbf{FRAME-SET B} is from another shot of the SAME EDITED video.
The user's edit instruction was: \texttt{[EDIT REQUEST]}.
Rate how CONSISTENT the two shots are at showing the SAME edited result, on a 0--5 INTEGER scale considering:
same edited entity (same character/object appearance, not different ones);
same style/treatment (lighting, color grading, finish);
and same level of edit applied (not one shot edited and the other not).

\textbf{Evaluation scope.}
Both frame sets are already selected from shots where this same requested edit should be evaluated.
Compare only the visible evidence relevant to the requested edit in each frame set.
The edited target may be visible only in part.
Judge whether the visible parts in both frame sets are consistent with the same requested edit.
Do not require the same crop, pose, full body, full object, or viewpoint across shots.
If one frame set has no relevant visible evidence for the requested edit, the consistency is unverifiable and should receive a low score.
Judge only the requested edit above.
Ignore unrelated edits, unrelated scene changes, and source preservation issues unless they make the requested edit impossible to compare.

\textbf{Strict score 0--5.}
Most multi-shot edits drift; reserve 5 for genuinely identical-feeling results.
\textbf{0}: totally inconsistent, with clearly different or missing edited results across the two frame sets;
\textbf{1}: barely consistent or not enough relevant visible evidence to compare;
\textbf{2}: noticeable inconsistency (different colors/proportions/details);
\textbf{3}: mostly consistent, minor drift;
\textbf{4}: strongly consistent, only tiny variations;
\textbf{5}: perfectly consistent---same edited result in both shots.
Output ONLY a single integer 0--5. No explanation.

\subsection{Anonymization and Evaluation Order}

Each request evaluates one anonymous model output, and no call presents competing model candidates.
Thus, there is no within-call model order to randomize.
The ORIGINAL/EDITED roles in EE remain fixed and explicitly labeled because they are semantically asymmetric; CSEP frame sets are ordered by shot index.
The three judges process identical visual inputs independently, and their invocation order does not enter aggregation.

\subsection{Individual-Judge Robustness and Disagreement}

To test dependence on a particular evaluator, we separately aggregate the stored GPT-5.5, Claude~Sonnet~4.6, and Qwen3.5 judgments and compare each model ranking with the main three-judge ensemble.
Qwen3.5 provides the non-proprietary evaluator setting.
All three individual judges produce the same model ordering as the ensemble for both EE and CSEP, yielding a Spearman rank correlation of $\rho=1.00$ in every case.
The edit-strength versus preservation pattern is therefore unchanged under each individual judge.

\section{Metric Variant Analysis}
\label{sec:supp_metric_variants}

We compare alternative formulations for two metrics whose design choices can be directly evaluated against the corresponding human judgments.
Table~\ref{tab:metric_ablation} reports the Spearman correlation of each variant with its corresponding human target from the human-alignment study in the main paper.
For EE, CLIP-style text--image scoring serves as a proxy baseline, while the VLM judge directly evaluates the conditional editing question given the source frame and instruction.
For NEP, the whole-frame DINOv2 variant ignores the intended edit region, whereas the mask-aware version isolates preservation outside the edited area.
The results show that instruction-conditioned VLM judgment and mask-aware preservation measurement align better with human assessments than their simpler alternatives.

\begin{table}[h]
\centering
\footnotesize
\setlength{\tabcolsep}{4pt}
\renewcommand{\arraystretch}{1.0}
\caption{Comparison of metric variants against the corresponding human targets; higher Spearman correlation indicates better human alignment.}
\label{tab:metric_ablation}
\begin{tabular}{lll c}
\toprule
Metric & Variant & Human target & $\rho$ \\
\midrule
EE & CLIP-style score & Edit success & 0.40 \\
EE & VLM judge & Edit success & \textbf{0.62} \\
\midrule
NEP & Whole-frame DINOv2 & Within-shot preservation & 0.41 \\
NEP & Mask-aware DINOv2 & Within-shot preservation & \textbf{0.68} \\
\bottomrule
\end{tabular}
\end{table}

\subsection{Shot-Count Gate and CSEP Aggregation}
The gate-removal comparison gives generated-source task-macro EE of 0.421/0.484 (gated/ungated) for Seedance~2.0 and 0.423/0.500 for its Fast variant. The gate excludes semantic credit for shot-count-mismatched outputs.

Table~\ref{tab:review_csep_variants} compares the geometric mean $\sqrt{\gamma c}$ with the product $\gamma c$ and arithmetic mean $(\gamma+c)/2$. The unchanged-source control receives a higher arithmetic score because consistency can compensate for weak realization. The top two editors remain unchanged in the reported comparison.

\begin{table}[t]

\centering
\small
\caption{CSEP aggregation comparison. Rank correlations use geometric CSEP as the reference.}
\label{tab:review_csep_variants}
\begin{tabular*}{\columnwidth}{@{\extracolsep{\fill}}lccc@{}}
\toprule
Quantity & Geom. & Product & Arith.\\
\midrule
Source Identity CSEP & .064 & .014 & .220\\
Strict rank $\rho$ & -- & .964 & 1.000\\
Matched-only rank $\rho$ & -- & .786 & .893\\
\bottomrule
\end{tabular*}
\end{table}

\section{Metric Applicability}
\label{sec:supp_metric_applicability}

Not every metric is defined for every task family.
SCMR, PSQ, and TAC are defined for every task family, while correspondence-dependent metrics are included only where the corresponding capability is meaningful.
Non-applicable values are omitted rather than treated as failures; shot-count mismatches follow the Strict/Matched-only protocol in the main paper.

\begin{table}[t]
\centering
\small
\renewcommand{\arraystretch}{1.08}
\caption{Task-family applicability of the MSESpace metrics. Here, $n$ is the number of task families included in the corresponding cross-task average.}
\label{tab:metric_applicability}
\begin{tabular*}{\columnwidth}{@{\extracolsep{\fill}}l l c@{}}
\toprule
Metric & Applicable task families & $n$ \\
\midrule
SCMR & T1--T9                 & 9 \\
PSQ  & T1--T9                 & 9 \\
EE   & T1--T6, T8, T9         & 8 \\
CSEP & T1--T6, T9             & 7 \\
NEP  & T1--T3, T6, T9         & 5 \\
USP  & T1--T3, T7--T9         & 6 \\
TAC  & T1--T9                 & 9 \\
\bottomrule
\end{tabular*}
\end{table}

\section{Semantic Correspondence Audit}
\label{sec:supp_correspondence_audit}

\paragraph{Shot-count-matched outputs.}
We manually audit 160 shot-count-matched outputs from the generated-source evaluation, sampling 20 outputs per task from the pooled outputs of all evaluated models for each of the eight non-reordering task families.
For each output shot, annotators identify the corresponding source shot or mark it as unmatched; duplicated source identities, missing source shots, unmatched substitutions, and unintended order changes are then derived from these mappings.
No correspondence error is observed: all 160 outputs preserve one-to-one semantic correspondence under order pairing, with no duplicated, deleted, substituted, or unintentionally reordered shots (160/160; 95\% Clopper--Pearson CI: 97.7--100\%).

\paragraph{Shot-count-mismatched outputs.}
We additionally audit 100 outputs spanning the evaluated models and tasks for which $\hat{M}\neq M$.
Annotators distinguish detector-only false splits and false merges from genuine shot deletions, duplications or insertions, substitutions, and unintended reorderings.
Only one case (1/100) is attributable to a shot-detection error; the remaining 99 correspond to genuine shot-count changes in the edited outputs.
Thus, detector-only errors account for 1\% of the audited mismatches, while most zero contributions under Strict reflect actual structural changes rather than shot detection.

\paragraph{Requested-order correspondence.}
For shot reordering, we audit 100 shot-count-matched outputs sampled from Seedance~2.0, Wan~2.7, Kling~v3, and HappyHorse by mapping every output shot to its source-shot identity and comparing the recovered sequence with the requested permutation.
Only 25 outputs exactly follow the requested order, yielding an exact-order accuracy of 25\%; these successful cases comprise 12 Seedance~2.0, 6 Wan~2.7, 4 Kling~v3, and 3 HappyHorse outputs.
This audit directly quantifies semantic order accuracy alongside the order-aligned USP; TAC is evaluated separately and measures only boundary-anchor placement.

\section{Independent Per-Shot Editing}
\label{sec:additional_validation}

We apply Seedance~2.0 independently to the source shots and concatenate the edited results. The comparison uses the 560-instruction generated-source set and three VLM judges; Table~\ref{tab:review_per_shot} reports Strict task-macro scores. Independent editing attains higher EE, but lower shot-count reliability, CSEP, NEP, and USP.

\begin{table}[t]

\centering
\small
\caption{Full-video and independent per-shot editing. Correspondence-dependent scores are Strict.}
\label{tab:review_per_shot}
\begin{tabular*}{\columnwidth}{@{\extracolsep{\fill}}lrr@{}}
\toprule
Metric & Full-video & Per-shot\\
\midrule
SCMR (\%) & 87.12 & 68.19\\
PSQ & .598 & .587\\
EE & .421 & .547\\
CSEP & .370 & .331\\
NEP & .859 & .801\\
USP & .786 & .437\\
\bottomrule
\end{tabular*}
\end{table}

\section{Sampling Stability}
\label{sec:supp_sampling_stability}

We evaluate three independently sampled outputs per prompt for Seedance~2.0 and Seedance~2.0~Fast to examine sensitivity to generation stochasticity.
Table~\ref{tab:retry_stability} reports the mean and standard deviation across the three outputs.
The relative capability profiles of the two variants remain stable across samples: normalized-score standard deviations are at most 0.018, SCMR varies by at most 1.6 percentage points, and the ordering of their structural, semantic, and preservation capabilities is unchanged.
This supports the single-sample trends reported in the main comparison while keeping the Retry-3 study separate from its $K=1$ results.

\begin{table}[t]
\centering
\footnotesize
\renewcommand{\arraystretch}{1.05}
\caption{Separate Retry-3 stability analysis on the generated-source split. Each cell reports mean$_{\pm\mathrm{std}}$ across three sampled outputs. Correspondence-dependent metrics use Strict/Matched-only (S/M). These results are not used in the main comparison.}
\label{tab:retry_stability}
\begin{tabular*}{\columnwidth}{@{\extracolsep{\fill}}lcc@{}}
\toprule
Metric & Seedance~2.0 & Seedance~2.0~Fast \\
\midrule
SCMR (\%) & \(88.8_{\pm1.6}\) & \(86.2_{\pm1.0}\) \\
PSQ & \(0.5984_{\pm0.0002}\) & \(0.5825_{\pm0.0002}\) \\
EE (S/M) & \(0.428_{\pm0.007}/0.465_{\pm0.001}\) & \(0.433_{\pm0.011}/0.472_{\pm0.010}\) \\
CSEP (S/M) & \(0.372_{\pm0.005}/0.413_{\pm0.005}\) & \(0.378_{\pm0.010}/0.423_{\pm0.004}\) \\
NEP (S/M) & \(0.877_{\pm0.015}/0.968_{\pm0.004}\) & \(0.869_{\pm0.016}/0.967_{\pm0.002}\) \\
USP (S/M) & \(0.799_{\pm0.012}/0.932_{\pm0.005}\) & \(0.764_{\pm0.018}/0.925_{\pm0.010}\) \\
TAC & \(0.866_{\pm0.015}\) & \(0.844_{\pm0.010}\) \\
\bottomrule
\end{tabular*}
\end{table}

\section{Task-Level Analysis}
\label{sec:supp_task_analysis}

Tables~\ref{tab:kling_v3_per_task}--\ref{tab:videocof_per_task} provide the complete task-wise results for the remaining evaluated systems.
Together with the Seedance breakdown in the main paper, they show that task difficulty is not captured by a single ordering of models.
Instead, performance depends on whether failure arises from edit realization, cross-shot persistence, or loss of detected source--output correspondence.

The Strict/Matched-only separation makes this distinction particularly visible.
VideoCoF exhibits low SCMR across all task families but high Matched-only preservation, indicating that correspondence loss is a major bottleneck under the current detection protocol even when retained correspondences are preserved.
Kiwi-Edit shows a similar separation on background replacement and composite editing.
The most striking case is Wan~2.7 on cinematic reframing: its SCMR is only 28.3\%, while Matched-only EE reaches 0.725.
Thus, a model can conditionally perform the requested edit yet obtain low joint reliability when detected correspondence is not retained.

Cross-shot persistence forms a second bottleneck.
On composite editing, every evaluated model obtains lower Matched-only CSEP than EE, but CSEP combines realization and consistency, so this gap alone does not isolate inconsistent propagation.
Conversely, strong global-editing performance does not guarantee detected structural reliability: Wan~2.7 and HappyHorse are effective on global appearance changes, but both degrade on shot reordering or selective reframing.
These results reinforce the need to report capability profiles rather than collapse semantic success, preservation, and shot-structure reliability into a single score.

\begin{table*}[t]
\centering
\footnotesize
\setlength{\tabcolsep}{4pt}
\renewcommand{\arraystretch}{1.05}
\caption{Per-task results of Kling~v3. SCMR is reported as a percentage. Correspondence-dependent metrics use Strict/Matched-only (S/M); other populated entries report the prompt-level mean and, where available, standard deviation.}
\label{tab:kling_v3_per_task}
\begin{tabular*}{\textwidth}{@{\extracolsep{\fill}}lccc@{}}
\toprule
Task & SCMR & PSQ & TAC \\
\midrule
T1 & 72.4 & \(0.481_{\pm0.040}\) & \(0.697_{\pm0.441}\) \\
T2 & 79.3 & \(0.473_{\pm0.044}\) & \(0.746_{\pm0.407}\) \\
T3 & 67.9 & \(0.480_{\pm0.042}\) & \(0.630_{\pm0.457}\) \\
T4 & 79.3 & \(0.551_{\pm0.065}\) & \(0.773_{\pm0.398}\) \\
T5 & 87.9 & \(0.477_{\pm0.039}\) & \(0.837_{\pm0.333}\) \\
T6 & 77.6 & \(0.485_{\pm0.040}\) & \(0.728_{\pm0.406}\) \\
T7 & 75.0 & \(0.483_{\pm0.047}\) & \(0.609_{\pm0.382}\) \\
T8 & 62.1 & \(0.474_{\pm0.046}\) & \(0.575_{\pm0.478}\) \\
T9 & 65.5 & \(0.479_{\pm0.043}\) & \(0.634_{\pm0.466}\) \\
\midrule
Mean & 74.1 & \(0.487_{\pm0.045}\) & \(0.692_{\pm0.419}\) \\
\bottomrule
\end{tabular*}

\begin{tabular*}{\textwidth}{@{\extracolsep{\fill}}lcccc@{}}
\toprule
Task & EE (S/M) & CSEP (S/M) & NEP (S/M) & USP (S/M) \\
\midrule
T1 & \(0.270_{\pm0.312}/0.374_{\pm0.309}\) & \(0.151_{\pm0.209}/0.227_{\pm0.221}\) & \(0.640_{\pm0.463}/0.950_{\pm0.135}\) & \(0.617_{\pm0.458}/0.916_{\pm0.178}\) \\
T2 & \(0.377_{\pm0.336}/0.476_{\pm0.308}\) & \(0.294_{\pm0.305}/0.398_{\pm0.290}\) & \(0.718_{\pm0.414}/0.939_{\pm0.111}\) & \(0.644_{\pm0.458}/0.941_{\pm0.139}\) \\
T3 & \(0.306_{\pm0.355}/0.450_{\pm0.347}\) & \(0.177_{\pm0.284}/0.325_{\pm0.318}\) & \(0.529_{\pm0.496}/0.986_{\pm0.023}\) & \(0.626_{\pm0.454}/0.927_{\pm0.151}\) \\
T4 & \(0.497_{\pm0.410}/0.627_{\pm0.360}\) & \(0.482_{\pm0.355}/0.608_{\pm0.286}\) & -- & -- \\
T5 & \(0.708_{\pm0.369}/0.805_{\pm0.274}\) & \(0.609_{\pm0.292}/0.692_{\pm0.196}\) & -- & -- \\
T6 & \(0.267_{\pm0.251}/0.344_{\pm0.234}\) & \(0.270_{\pm0.240}/0.347_{\pm0.216}\) & \(0.723_{\pm0.405}/0.937_{\pm0.091}\) & -- \\
T7 & -- & -- & -- & \(0.490_{\pm0.329}/0.653_{\pm0.189}\) \\
T8 & \(0.090_{\pm0.207}/0.144_{\pm0.248}\) & -- & -- & \(0.583_{\pm0.471}/0.940_{\pm0.130}\) \\
T9 & \(0.270_{\pm0.256}/0.413_{\pm0.202}\) & \(0.140_{\pm0.161}/0.280_{\pm0.109}\) & \(0.621_{\pm0.469}/0.965_{\pm0.062}\) & \(0.340_{\pm0.470}/0.959_{\pm0.094}\) \\
\midrule
Mean & \(0.348_{\pm0.312}/0.454_{\pm0.285}\) & \(0.303_{\pm0.264}/0.411_{\pm0.233}\) & \(0.646_{\pm0.449}/0.955_{\pm0.084}\) & \(0.550_{\pm0.440}/0.889_{\pm0.147}\) \\
\bottomrule
\end{tabular*}
\end{table*}

\begin{table*}[t]
\centering
\footnotesize
\setlength{\tabcolsep}{4pt}
\renewcommand{\arraystretch}{1.05}
\caption{Per-task results of Kiwi-Edit. Reporting follows Table~\ref{tab:kling_v3_per_task}.}
\label{tab:kiwiedit_per_task}
\begin{tabular*}{\textwidth}{@{\extracolsep{\fill}}lccc@{}}
\toprule
Task & SCMR & PSQ & TAC \\
\midrule
T1 & 61.7 & \(0.554_{\pm0.049}\) & \(0.594_{\pm0.473}\) \\
T2 & 65.0 & \(0.544_{\pm0.047}\) & \(0.635_{\pm0.466}\) \\
T3 & 61.2 & \(0.568_{\pm0.046}\) & \(0.598_{\pm0.476}\) \\
T4 & 58.3 & \(0.578_{\pm0.038}\) & \(0.572_{\pm0.484}\) \\
T5 & 61.7 & \(0.513_{\pm0.064}\) & \(0.606_{\pm0.478}\) \\
T6 & 45.0 & \(0.522_{\pm0.055}\) & \(0.443_{\pm0.490}\) \\
T7 & 73.3 & \(0.546_{\pm0.055}\) & \(0.617_{\pm0.388}\) \\
T8 & 68.3 & \(0.529_{\pm0.059}\) & \(0.668_{\pm0.455}\) \\
T9 & 50.0 & \(0.540_{\pm0.051}\) & \(0.485_{\pm0.487}\) \\
\midrule
Mean & 60.5 & \(0.544_{\pm0.052}\) & \(0.580_{\pm0.466}\) \\
\bottomrule
\end{tabular*}

\begin{tabular*}{\textwidth}{@{\extracolsep{\fill}}lcccc@{}}
\toprule
Task & EE (S/M) & CSEP (S/M) & NEP (S/M) & USP (S/M) \\
\midrule
T1 & \(0.354_{\pm0.359}/0.573_{\pm0.287}\) & \(0.142_{\pm0.223}/0.283_{\pm0.244}\) & \(0.334_{\pm0.323}/0.599_{\pm0.160}\) & \(0.291_{\pm0.303}/0.508_{\pm0.220}\) \\
T2 & \(0.306_{\pm0.298}/0.470_{\pm0.242}\) & \(0.235_{\pm0.240}/0.389_{\pm0.187}\) & \(0.364_{\pm0.317}/0.589_{\pm0.169}\) & \(0.250_{\pm0.306}/0.513_{\pm0.233}\) \\
T3 & \(0.386_{\pm0.398}/0.630_{\pm0.322}\) & \(0.158_{\pm0.278}/0.333_{\pm0.324}\) & \(0.305_{\pm0.356}/0.655_{\pm0.198}\) & \(0.304_{\pm0.287}/0.509_{\pm0.180}\) \\
T4 & \(0.375_{\pm0.365}/0.643_{\pm0.231}\) & \(0.319_{\pm0.306}/0.547_{\pm0.186}\) & -- & -- \\
T5 & \(0.540_{\pm0.446}/0.875_{\pm0.153}\) & \(0.414_{\pm0.357}/0.671_{\pm0.178}\) & -- & -- \\
T6 & \(0.250_{\pm0.296}/0.555_{\pm0.154}\) & \(0.206_{\pm0.262}/0.458_{\pm0.189}\) & \(0.285_{\pm0.332}/0.648_{\pm0.111}\) & -- \\
T7 & -- & -- & -- & \(0.286_{\pm0.210}/0.391_{\pm0.137}\) \\
T8 & \(0.297_{\pm0.310}/0.434_{\pm0.284}\) & -- & -- & \(0.369_{\pm0.292}/0.539_{\pm0.176}\) \\
T9 & \(0.202_{\pm0.247}/0.404_{\pm0.200}\) & \(0.102_{\pm0.178}/0.320_{\pm0.171}\) & \(0.334_{\pm0.368}/0.679_{\pm0.195}\) & \(0.197_{\pm0.319}/0.651_{\pm0.186}\) \\
\midrule
Mean & \(0.339_{\pm0.340}/0.573_{\pm0.234}\) & \(0.225_{\pm0.263}/0.429_{\pm0.211}\) & \(0.324_{\pm0.339}/0.634_{\pm0.166}\) & \(0.283_{\pm0.286}/0.519_{\pm0.189}\) \\
\bottomrule
\end{tabular*}
\end{table*}

\begin{table*}[t]
\centering
\footnotesize
\setlength{\tabcolsep}{4pt}
\renewcommand{\arraystretch}{1.05}
\caption{Per-task results of HappyHorse. Reporting follows Table~\ref{tab:kling_v3_per_task}.}
\label{tab:happyhorse_per_task}
\begin{tabular*}{\textwidth}{@{\extracolsep{\fill}}lccc@{}}
\toprule
Task & SCMR & PSQ & TAC \\
\midrule
T1 & 90.0 & \(0.622_{\pm0.035}\) & \(0.834_{\pm0.279}\) \\
T2 & 93.3 & \(0.620_{\pm0.034}\) & \(0.863_{\pm0.232}\) \\
T3 & 86.2 & \(0.620_{\pm0.033}\) & \(0.799_{\pm0.320}\) \\
T4 & 86.4 & \(0.655_{\pm0.032}\) & \(0.801_{\pm0.318}\) \\
T5 & 87.0 & \(0.614_{\pm0.030}\) & \(0.806_{\pm0.313}\) \\
T6 & 90.0 & \(0.628_{\pm0.038}\) & \(0.848_{\pm0.283}\) \\
T7 & 72.0 & \(0.632_{\pm0.034}\) & \(0.596_{\pm0.382}\) \\
T8 & 69.2 & \(0.619_{\pm0.031}\) & \(0.645_{\pm0.430}\) \\
T9 & 90.5 & \(0.627_{\pm0.034}\) & \(0.839_{\pm0.274}\) \\
\midrule
Mean & 85.0 & \(0.626_{\pm0.034}\) & \(0.781_{\pm0.315}\) \\
\bottomrule
\end{tabular*}

\begin{tabular*}{\textwidth}{@{\extracolsep{\fill}}lcccc@{}}
\toprule
Task & EE (S/M) & CSEP (S/M) & NEP (S/M) & USP (S/M) \\
\midrule
T1 & \(0.708_{\pm0.317}/0.787_{\pm0.221}\) & \(0.587_{\pm0.329}/0.688_{\pm0.237}\) & \(0.823_{\pm0.296}/0.924_{\pm0.057}\) & \(0.782_{\pm0.319}/0.887_{\pm0.145}\) \\
T2 & \(0.684_{\pm0.272}/0.733_{\pm0.207}\) & \(0.544_{\pm0.255}/0.594_{\pm0.203}\) & \(0.853_{\pm0.273}/0.923_{\pm0.123}\) & \(0.807_{\pm0.301}/0.908_{\pm0.089}\) \\
T3 & \(0.634_{\pm0.374}/0.735_{\pm0.296}\) & \(0.415_{\pm0.376}/0.526_{\pm0.347}\) & \(0.760_{\pm0.385}/0.950_{\pm0.034}\) & \(0.775_{\pm0.335}/0.905_{\pm0.111}\) \\
T4 & \(0.702_{\pm0.366}/0.812_{\pm0.254}\) & \(0.646_{\pm0.312}/0.747_{\pm0.188}\) & -- & -- \\
T5 & \(0.665_{\pm0.315}/0.765_{\pm0.185}\) & \(0.547_{\pm0.256}/0.629_{\pm0.146}\) & -- & -- \\
T6 & \(0.604_{\pm0.294}/0.671_{\pm0.221}\) & \(0.572_{\pm0.285}/0.635_{\pm0.219}\) & \(0.768_{\pm0.283}/0.853_{\pm0.112}\) & -- \\
T7 & -- & -- & -- & \(0.453_{\pm0.322}/0.629_{\pm0.171}\) \\
T8 & \(0.282_{\pm0.308}/0.407_{\pm0.291}\) & -- & -- & \(0.571_{\pm0.406}/0.825_{\pm0.109}\) \\
T9 & \(0.627_{\pm0.291}/0.693_{\pm0.214}\) & \(0.515_{\pm0.265}/0.570_{\pm0.213}\) & \(0.818_{\pm0.290}/0.909_{\pm0.079}\) & \(0.313_{\pm0.542}/0.939\) \\
\midrule
Mean & \(0.613_{\pm0.317}/0.700_{\pm0.236}\) & \(0.547_{\pm0.297}/0.627_{\pm0.222}\) & \(0.805_{\pm0.305}/0.912_{\pm0.081}\) & \(0.617_{\pm0.371}/0.849_{\pm0.125}\) \\
\bottomrule
\end{tabular*}
\end{table*}

\begin{table*}[t]
\centering
\footnotesize
\setlength{\tabcolsep}{4pt}
\renewcommand{\arraystretch}{1.05}
\caption{Per-task results of Wan~2.7. Reporting follows Table~\ref{tab:kling_v3_per_task}.}
\label{tab:wan27_per_task}
\begin{tabular*}{\textwidth}{@{\extracolsep{\fill}}lccc@{}}
\toprule
Task & SCMR & PSQ & TAC \\
\midrule
T1 & 78.3 & \(0.601_{\pm0.039}\) & \(0.768_{\pm0.404}\) \\
T2 & 93.3 & \(0.597_{\pm0.038}\) & \(0.898_{\pm0.250}\) \\
T3 & 85.0 & \(0.601_{\pm0.037}\) & \(0.828_{\pm0.349}\) \\
T4 & 88.3 & \(0.618_{\pm0.042}\) & \(0.843_{\pm0.310}\) \\
T5 & 92.9 & \(0.542_{\pm0.050}\) & \(0.888_{\pm0.250}\) \\
T6 & 92.5 & \(0.606_{\pm0.036}\) & \(0.899_{\pm0.258}\) \\
T7 & 62.7 & \(0.599_{\pm0.044}\) & \(0.500_{\pm0.409}\) \\
T8 & 28.3 & \(0.595_{\pm0.039}\) & \(0.263_{\pm0.423}\) \\
T9 & 90.3 & \(0.604_{\pm0.037}\) & \(0.872_{\pm0.292}\) \\
\midrule
Mean & 79.1 & \(0.596_{\pm0.040}\) & \(0.751_{\pm0.327}\) \\
\bottomrule
\end{tabular*}

\begin{tabular*}{\textwidth}{@{\extracolsep{\fill}}lcccc@{}}
\toprule
Task & EE (S/M) & CSEP (S/M) & NEP (S/M) & USP (S/M) \\
\midrule
T1 & \(0.618_{\pm0.378}/0.789_{\pm0.213}\) & \(0.492_{\pm0.343}/0.675_{\pm0.188}\) & \(0.709_{\pm0.400}/0.923_{\pm0.081}\) & \(0.643_{\pm0.423}/0.869_{\pm0.205}\) \\
T2 & \(0.726_{\pm0.263}/0.778_{\pm0.182}\) & \(0.559_{\pm0.281}/0.610_{\pm0.233}\) & \(0.877_{\pm0.251}/0.944_{\pm0.053}\) & \(0.835_{\pm0.307}/0.940_{\pm0.072}\) \\
T3 & \(0.576_{\pm0.364}/0.678_{\pm0.294}\) & \(0.369_{\pm0.348}/0.475_{\pm0.324}\) & \(0.769_{\pm0.393}/0.966_{\pm0.024}\) & \(0.800_{\pm0.353}/0.947_{\pm0.077}\) \\
T4 & \(0.764_{\pm0.317}/0.865_{\pm0.158}\) & \(0.692_{\pm0.275}/0.784_{\pm0.113}\) & -- & -- \\
T5 & \(0.906_{\pm0.259}/0.976_{\pm0.050}\) & \(0.780_{\pm0.228}/0.840_{\pm0.066}\) & -- & -- \\
T6 & \(0.727_{\pm0.258}/0.785_{\pm0.157}\) & \(0.635_{\pm0.240}/0.686_{\pm0.162}\) & \(0.818_{\pm0.249}/0.887_{\pm0.072}\) & -- \\
T7 & -- & -- & -- & \(0.400_{\pm0.342}/0.638_{\pm0.180}\) \\
T8 & \(0.206_{\pm0.372}/0.725_{\pm0.330}\) & -- & -- & \(0.234_{\pm0.396}/0.826_{\pm0.245}\) \\
T9 & \(0.730_{\pm0.280}/0.808_{\pm0.147}\) & \(0.449_{\pm0.289}/0.561_{\pm0.194}\) & \(0.800_{\pm0.289}/0.888_{\pm0.105}\) & \(0.767_{\pm0.383}/0.944_{\pm0.051}\) \\
\midrule
Mean & \(0.657_{\pm0.311}/0.801_{\pm0.191}\) & \(0.568_{\pm0.286}/0.662_{\pm0.183}\) & \(0.795_{\pm0.316}/0.922_{\pm0.067}\) & \(0.613_{\pm0.367}/0.861_{\pm0.138}\) \\
\bottomrule
\end{tabular*}
\end{table*}

\begin{table*}[t]
\centering
\footnotesize
\setlength{\tabcolsep}{4pt}
\renewcommand{\arraystretch}{1.05}
\caption{Per-task results of VideoCoF. Reporting follows Table~\ref{tab:kling_v3_per_task}; implementation and temporal normalization are described in Sec.~\ref{sec:supp_input_adaptation}.}
\label{tab:videocof_per_task}
\begin{tabular*}{\textwidth}{@{\extracolsep{\fill}}lccc@{}}
\toprule
Task & SCMR & PSQ & TAC \\
\midrule
T1 & 40.0 & \(0.587_{\pm0.044}\) & \(0.390_{\pm0.478}\) \\
T2 & 45.0 & \(0.591_{\pm0.042}\) & \(0.434_{\pm0.481}\) \\
T3 & 46.2 & \(0.584_{\pm0.043}\) & \(0.438_{\pm0.476}\) \\
T4 & 50.0 & \(0.588_{\pm0.043}\) & \(0.463_{\pm0.474}\) \\
T5 & 38.3 & \(0.587_{\pm0.044}\) & \(0.363_{\pm0.467}\) \\
T6 & 45.0 & \(0.588_{\pm0.043}\) & \(0.431_{\pm0.480}\) \\
T7 & 35.0 & \(0.597_{\pm0.046}\) & \(0.306_{\pm0.421}\) \\
T8 & 41.7 & \(0.591_{\pm0.042}\) & \(0.393_{\pm0.472}\) \\
T9 & 40.0 & \(0.586_{\pm0.045}\) & \(0.388_{\pm0.475}\) \\
\midrule
Mean & 42.4 & \(0.589_{\pm0.044}\) & \(0.401_{\pm0.469}\) \\
\bottomrule
\end{tabular*}

\begin{tabular*}{\textwidth}{@{\extracolsep{\fill}}lcccc@{}}
\toprule
Task & EE (S/M) & CSEP (S/M) & NEP (S/M) & USP (S/M) \\
\midrule
T1 & \(0.147_{\pm0.250}/0.369_{\pm0.274}\) & \(0.067_{\pm0.153}/0.241_{\pm0.209}\) & \(0.309_{\pm0.441}/0.926_{\pm0.051}\) & \(0.318_{\pm0.437}/0.890_{\pm0.125}\) \\
T2 & \(0.252_{\pm0.332}/0.561_{\pm0.266}\) & \(0.144_{\pm0.210}/0.382_{\pm0.160}\) & \(0.403_{\pm0.469}/0.935_{\pm0.069}\) & \(0.245_{\pm0.390}/0.821_{\pm0.167}\) \\
T3 & \(0.228_{\pm0.328}/0.494_{\pm0.319}\) & \(0.115_{\pm0.217}/0.340_{\pm0.253}\) & \(0.297_{\pm0.442}/0.934_{\pm0.095}\) & \(0.400_{\pm0.454}/0.892_{\pm0.124}\) \\
T4 & \(0.050_{\pm0.117}/0.100_{\pm0.150}\) & \(0.091_{\pm0.164}/0.181_{\pm0.194}\) & -- & -- \\
T5 & \(0.144_{\pm0.211}/0.375_{\pm0.171}\) & \(0.155_{\pm0.216}/0.405_{\pm0.138}\) & -- & -- \\
T6 & \(0.036_{\pm0.137}/0.080_{\pm0.196}\) & \(0.048_{\pm0.136}/0.108_{\pm0.189}\) & \(0.411_{\pm0.461}/0.913_{\pm0.076}\) & -- \\
T7 & -- & -- & -- & \(0.198_{\pm0.285}/0.567_{\pm0.142}\) \\
T8 & \(0.187_{\pm0.315}/0.448_{\pm0.349}\) & -- & -- & \(0.376_{\pm0.453}/0.901_{\pm0.101}\) \\
T9 & \(0.139_{\pm0.227}/0.349_{\pm0.237}\) & \(0.084_{\pm0.162}/0.316_{\pm0.160}\) & \(0.349_{\pm0.445}/0.896_{\pm0.100}\) & \(0.129_{\pm0.322}/0.906_{\pm0.086}\) \\
\midrule
Mean & \(0.148_{\pm0.240}/0.347_{\pm0.245}\) & \(0.101_{\pm0.180}/0.282_{\pm0.186}\) & \(0.354_{\pm0.452}/0.921_{\pm0.078}\) & \(0.278_{\pm0.390}/0.830_{\pm0.124}\) \\
\bottomrule
\end{tabular*}
\end{table*}

\section{Qualitative Failure Cases}
\label{sec:supp_failure_cases}

\begin{figure*}[p]
    \centering
    \includegraphics[width=\textwidth,trim=0 150 0 10,clip]{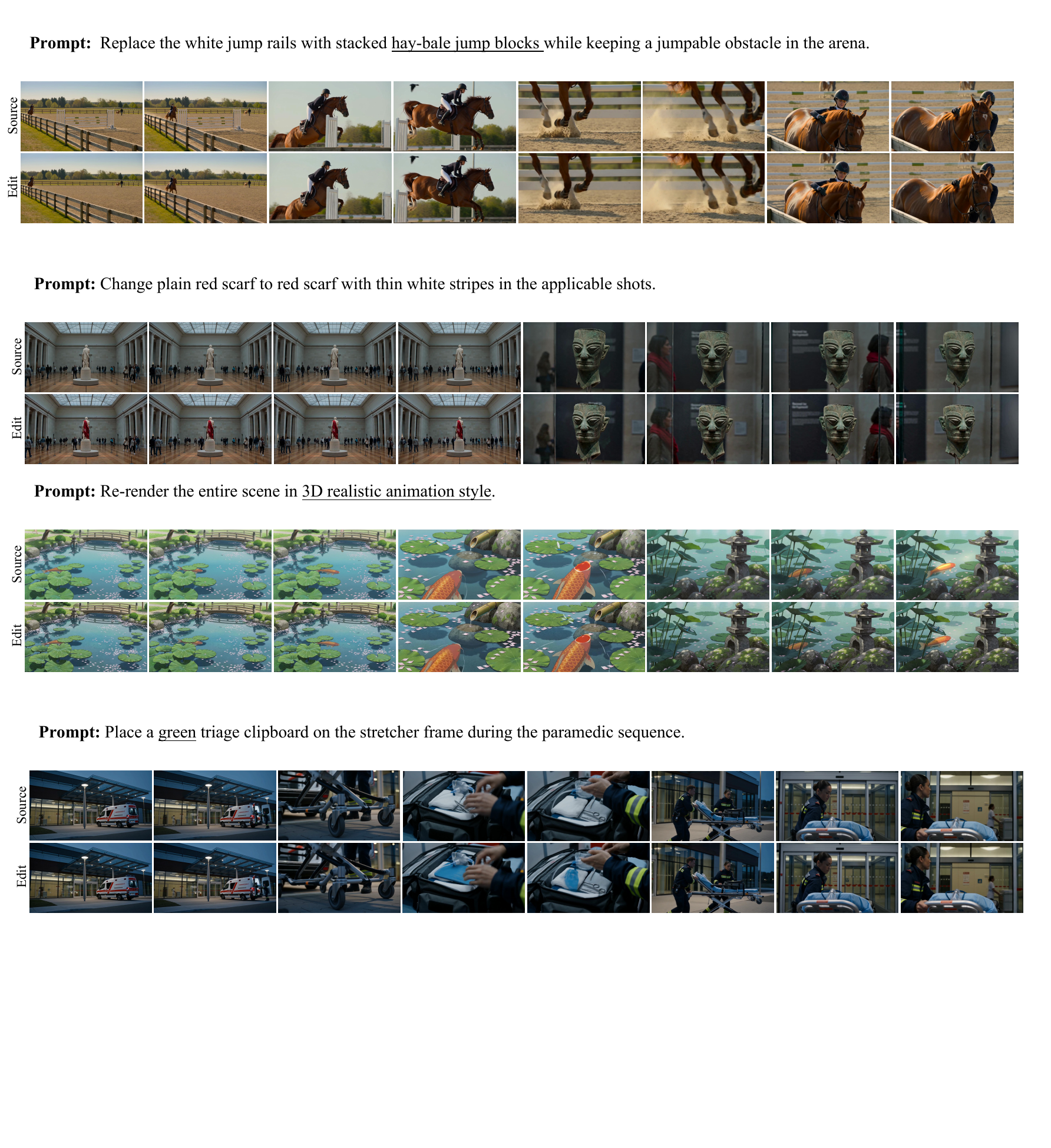}
    \caption{Representative semantic editing failures. From top to bottom, the outputs incompletely realize a requested object replacement, attribute modification, global style transfer, and object addition. These examples show that preserving plausible source content does not guarantee that the requested edit is correctly realized or propagated across its applicable shots.}
    \label{fig:failure_cases_semantic}
\end{figure*}

\begin{figure*}[p]
    \centering
    \includegraphics[width=\textwidth]{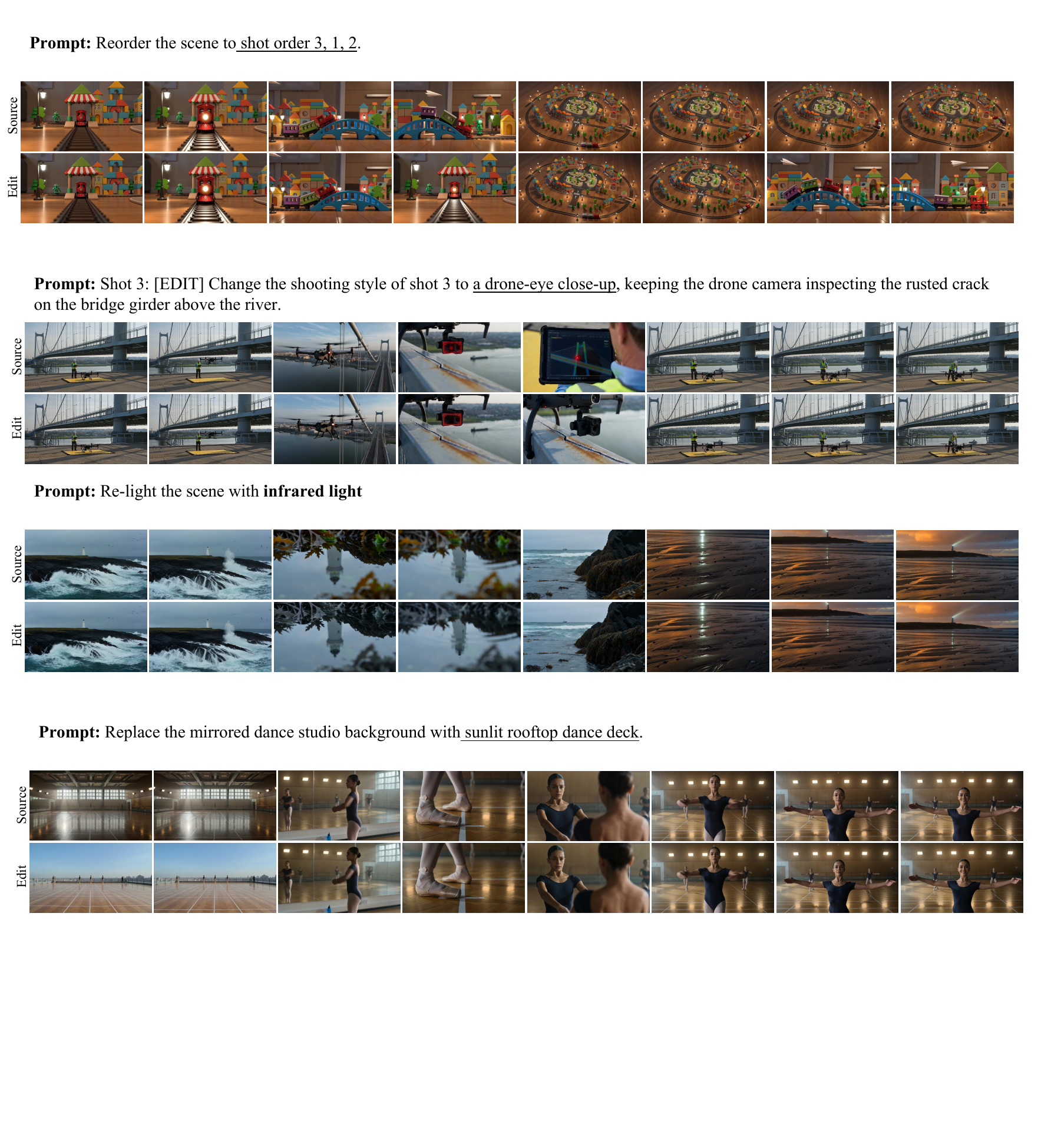}
    \caption{Representative structural and scope-related failures. From top to bottom, the outputs fail to follow the requested shot permutation, selected-shot cinematic reframing, global infrared relighting, and cross-shot background replacement. The examples expose complementary failures in shot-order control, selective editing, and consistent propagation.}
    \label{fig:failure_cases_structural}
\end{figure*}
\FloatBarrier

\end{document}